\documentclass[letterpaper]{article} 
\usepackage{aaai2027} 
\usepackage[hyphens]{url} 
\usepackage{graphicx} 
\usepackage{natbib} 
\usepackage{caption} 
\usepackage{amsmath}
\usepackage{booktabs}
\usepackage{multirow}

\title{HRFlowNet: Hierarchical Reaction-Driven GFlowNet for
Million-Scale Building-Block Libraries}
\author{
Kai Zhao\textsuperscript{\rm 1,\rm 2},
Haiyang Yu\textsuperscript{\rm 1}\corresponding,
Renjie Wang\textsuperscript{\rm 3,\rm 2},
Guodong Wu\textsuperscript{\rm 4},
Xinxin Su\textsuperscript{\rm 3},\\
Jiacai Yi\textsuperscript{\rm 5},
JunYuan Chen\textsuperscript{\rm 1},
Yidong Song\textsuperscript{\rm 6}\corresponding,
Yunxiang Zhao\textsuperscript{\rm 2}\corresponding
}
\affiliations{
\textsuperscript{\rm 1}Beijing University of Technology\\
\textsuperscript{\rm 2}Academy of Military Medical Sciences\\
\textsuperscript{\rm 3}National University of Defense Technology\\
\textsuperscript{\rm 4}Shandong Agricultural University\\
\textsuperscript{\rm 5}Hong Kong Baptist University\\
\textsuperscript{\rm 6}Nankai University\\
yuhaiyang@bjut.edu.cn, laliofchina@gmail.com, zhaoyx1993@163.com
}

\begin{document}

\maketitle

\begin{abstract}
Deep generative models have shown considerable promise for molecular design, but the limited synthetic accessibility of generated molecules remains a major obstacle to practical application. Reaction-driven Generative Flow Networks (GFlowNets) incorporate synthesis constraints by constructing
molecules through reaction templates and building blocks (BBs), yet million-scale BB libraries induce extremely large flat action spaces.
We propose the Hierarchical Reaction-Driven GFlowNet (HRFlowNet), a framework
for reaction-driven molecular generation over large BB libraries. HRFlowNet employs a reaction-aware hierarchical policy that factorizes action selection into reaction, role-specific cluster, and leaf decisions, enabling structured full-library BB selection without random BB subsampling during action selection. It further introduces a reaction-depth-aware reward designed to discourage unnecessarily long reaction trajectories and balance target-property optimization with retrosynthetic recoverability. HRFlowNet
operates over approximately $1.5$ million BBs and $71$ reaction templates.
Across five Uni-Dock-guided target optimization tasks under a common budget
of $64{,}000$ requested generation attempts per run, HRFlowNet achieves more
favorable docking scores
than RxnFlow while maintaining comparable AiZynthFinder planning success rates. These results show that hierarchical action-space factorization and reaction-depth-aware reward shaping together enable effective reaction-driven molecular generation over million-scale BB libraries.
\end{abstract}

\begin{links}
  \link{Code}{https://github.com/KaiZhao-bjut/HRFlowNet}
\end{links}

\section{Introduction}
Deep generative models enable \textit{de novo} molecular design
\cite{guan2023decompdiff,qu2024molcraft,lee2025genmol,li2025ed2mol,ruizbotella2026cocograph}
beyond predefined screening libraries \cite{Zhou2024,graff2021accelerating}.
However, strong computational scores do not ensure practical synthesizability.
The synthetic accessibility (SA) score, SCScore, and DFRscore
\cite{ertl2009estimation,coley2018scscore,kim2023dfrscore} are inexpensive
proxies for synthesizability, with SA widely used as an evaluation metric
for generated molecules \cite{pmlr-v202-jain23a,Schneuing2024}.
These proxies neither provide explicit synthesis routes nor fully capture
chemical constraints \cite{gao2020synthesizability}.

Reaction-driven methods instead construct molecules through predefined reactions and available building blocks (BBs), yielding explicit forward routes \cite{vinkers2003synopsis,bradshaw2019model,bradshaw2020barking,seo2023molecular,cretu2025synflownet,koziarski2024rgfn,seo2025generative,gainski2025scalable}. Scaling remains challenging because large BB libraries induce extremely large action spaces. RxnFlow \cite{seo2025generative} handles this large action space by
subsampling candidate actions at each update; consequently, each update
evaluates only a sampled subset of the full action space, motivating a
structured policy for million-scale action spaces.

We propose HRFlowNet, a Generative Flow Network (GFlowNet) framework
\cite{bengio2021flow,bengio2023gflownet} that factorizes full-library
action selection into reaction, role-specific cluster, and leaf decisions.
Its reaction-depth-aware reward discourages unnecessarily long
trajectories and balances property optimization with retrosynthetic
recoverability. We evaluate docking affinity, drug-likeness (QED)
\cite{bickerton2012quantifying}, and AiZynthFinder planning success on
five Uni-Dock-guided tasks. Our contributions are:

\begin{itemize}
\item \textbf{Reaction-aware hierarchical policy.}
We introduce a policy that factorizes action selection into reaction, role-specific cluster, and leaf decisions, enabling full-library BB selection without random BB subsampling.

\item \textbf{Reaction-depth-aware reward.}
We introduce a reaction-depth-dependent route reward designed to discourage unnecessarily long trajectories and balance target-property optimization with retrosynthetic recoverability.

\item \textbf{Target-guided and library-size evaluation.}
We evaluate five protein targets, study ADRB2 across BB-library sizes from $7$K to $1.49$M, and analyze the relationship between reaction depth and retrosynthetic planning success.
\end{itemize}

\section{Background}

\subsection{Generative Flow Networks}

GFlowNets define stochastic generative
processes over a directed acyclic state graph
$\mathcal{G}=(\mathcal{S},\mathcal{E})$~\cite{bengio2021flow,bengio2023gflownet}.
A complete trajectory
$\tau=(s_0,\ldots,s_n=x)$ terminates at $x\in\mathcal{X}$, and, given a
positive terminal reward $R(x)$, a GFlowNet targets the following
terminal-state distribution:

\begin{equation}
P_T(x)
=
\frac{R(x)}{Z},
\qquad
Z
=
\sum_{x'\in\mathcal{X}}R(x').
\end{equation}

Reward-proportional sampling can cover multiple high-reward modes, which is
useful when molecular design requires diverse, competitive candidates
\cite{jain2022biological,shen2024tacogfn}. A GFlowNet defines forward and
backward policies $P_F(s_{t+1}\mid s_t)$ and $P_B(s_t\mid s_{t+1})$. We adopt
the Trajectory Balance (TB) objective
\cite{malkin2022trajectory,malkin2022gflownets}:

\begin{equation}
\mathcal{L}_{\mathrm{TB}}(\tau)
=
\left(
\log
\frac{
Z
\prod_{t=0}^{n-1}
P_F(s_{t+1}\mid s_t)
}{
R(x)
\prod_{t=0}^{n-1}
P_B(s_t\mid s_{t+1})
}
\right)^2.
\label{eq:tb}
\end{equation}

Here, $Z>0$ is learnable; when TB holds over complete trajectories, the
terminal-state distribution is proportional to the reward.

\subsection{Reaction-Driven Molecular Generation}

Reaction-driven molecular generation constructs molecules using predefined
reaction templates and available BBs
\cite{vinkers2003synopsis,hartenfeller2012dogs,button2019automated,seo2023molecular}.
Each generated molecule therefore has an explicit forward route under the
template set, although this alone does not guarantee experimental
synthesizability. Generation first selects an initial BB
$b_0\in\mathcal{B}$ and then repeatedly applies a chemically applicable
reaction or terminates. Unimolecular reactions transform the current molecule,
whereas bimolecular reactions additionally select a compatible second BB;
incompatible actions are masked before normalization. Selecting this second
reactant from a million-scale library creates the dominant branching factor
and motivates a structured policy for large action spaces.

\begin{figure*}[!t]
    \centering
    \includegraphics[width=0.96\textwidth]{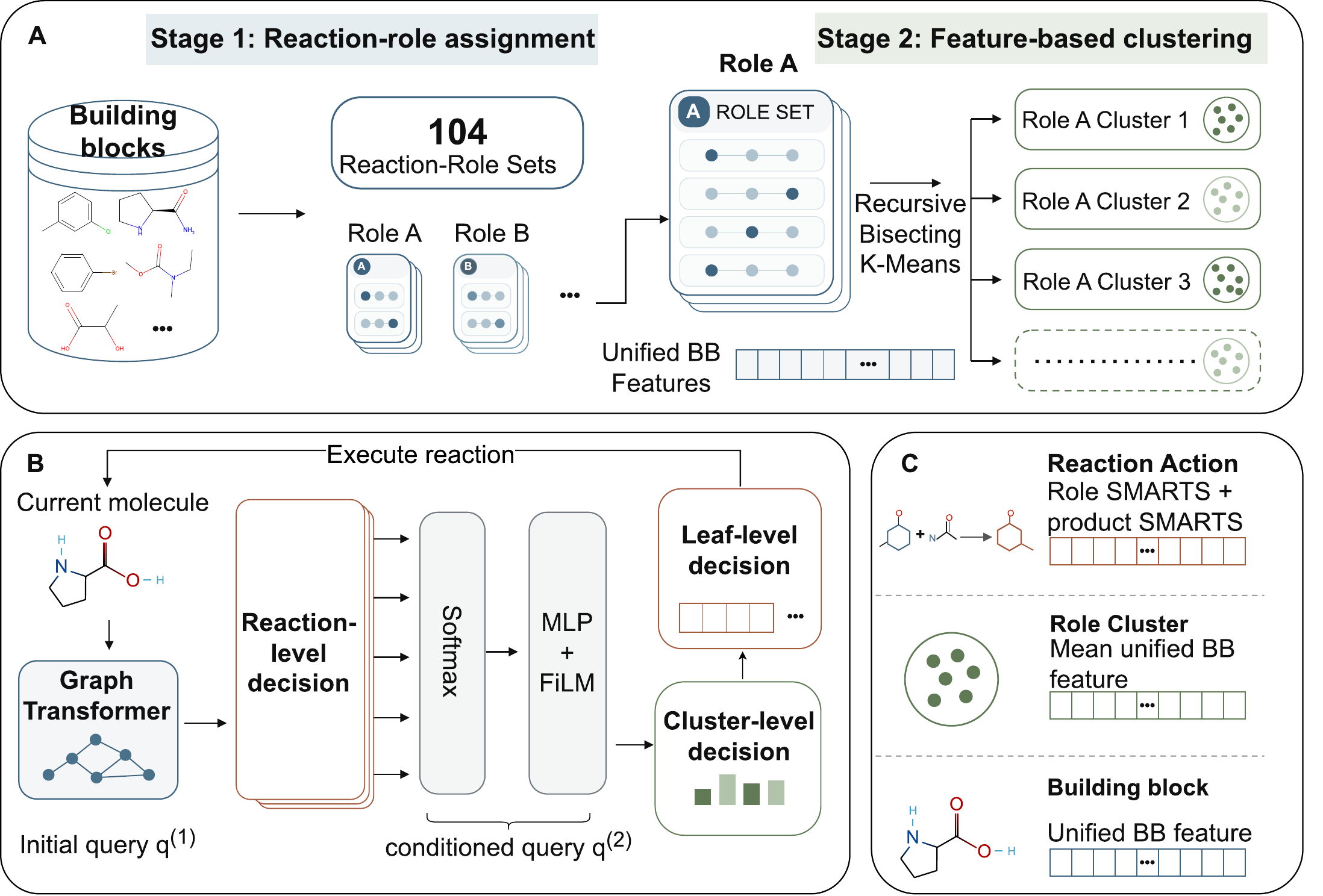}
    \caption{
    Overview of HRFlowNet.
    \textbf{(A)} Reaction-role assignment and role-specific bisecting
    $k$-means clustering of BBs.
    \textbf{(B)} For a non-source state, a Graph Transformer produces the initial
    query $q^{(1)}$. The reaction-level computation is expanded, while the
    cluster- and leaf-level decisions are shown as compact modules; all three
    levels follow the same candidate-scoring pattern, using independent masked
    softmaxes over their respective action sets. Query conditioning via MLP and
    FiLM follows
    the reaction and cluster selections, whereas the leaf decision executes a
    reaction or terminates the trajectory.
    The hierarchical policy, including the Graph Transformer, is jointly trained
    with $\log Z$ by minimizing the TB loss using Adam.
    \textbf{(C)} Candidate representations for reaction actions,
    role-specific clusters, and individual BBs.
    }
    \label{fig:architecture}
\end{figure*}

\section{Methodology}
\label{sec:methods}

\subsection{Reaction-Role-Aware Two-Stage Organization of Building Blocks}
\label{subsec:clustering}

To support hierarchical decision making over a million-scale BB library,
we organize the BBs offline in two stages (Figure~\ref{fig:architecture}(A)).
The first stage aligns BB organization with the reactant-side constraints
of the reaction templates, while the second divides each role-specific
candidate set into computationally manageable, feature-based clusters.

In the first stage, each reaction template is parsed using RDKit \cite{rdkit2024}, and every reactant query is reserialized as a SMARTS string. Reactant queries with identical reserialized SMARTS strings are merged into a common \emph{reaction role}, denoted by $\rho$. Because bimolecular templates contain two reactant positions and the same reactant SMARTS may be shared by multiple templates, the number of unique reaction roles is smaller than the total number of reactant positions. We filter the Enamine Comprehensive Catalog to retain BBs that match at least one reaction role. Each retained BB is then assigned, through substructure matching, to every role set $\mathcal{B}_{\rho}$ whose SMARTS query it satisfies. Because a BB may match multiple reactant SMARTS patterns, the resulting role sets are overlapping rather than mutually exclusive. This role-aware assignment ensures that all candidates considered under a given role satisfy the same reactant-side applicability constraint. A reaction role may be shared by several reaction templates; the corresponding template--role pairs remain distinct in the policy.

In the second stage, we construct a unified $1{,}202$-dimensional feature vector for each retained BB. It comprises a $1024$-bit radius-$2$ Morgan fingerprint \cite{morgan1965generation,rogers2010extended}, a $167$-bit MACCS fingerprint~\cite{durant2002reoptimization}, and $11$ RDKit-computed physicochemical descriptors~\cite{rdkit2024} covering molecular size and composition, hydrogen bonding, ring and conformational properties, lipophilicity, polarity, and $sp^3$ character. The $11$ physicochemical descriptor values are standardized to zero mean and unit variance using statistics computed over the complete retained BB library before being concatenated with the two binary fingerprints.

Within each reaction-role set $\mathcal{B}_{\rho}$, we cluster the unified feature vectors by bisecting $k$-means. We recursively split any cluster containing more than $K_{\max}$ BBs into two. Within each role, the resulting leaf clusters form a partition of $\mathcal{B}_{\rho}$; across roles, their memberships may overlap because the same BB can satisfy multiple reaction roles.

In terms of candidates explicitly scored per decision, flat BB selection for a required reaction role $\rho$ has cost $O(|\mathcal{B}_{\rho}|)$. HRFlowNet instead scores the role-specific cluster set $\mathcal{C}_{\rho}$ and at most $K_{\max}$ BBs in the selected cluster, giving a cost of $O(|\mathcal{C}_{\rho}|+K_{\max})$ without truncating the compatible BB set.

\subsection{Hierarchical Forward Policy}
\label{subsec:mdp}

Let $s_t=(m_t,\ell_t)$ denote the current state, where $m_t$ is the molecular intermediate and $\ell_t$ is the number of executed chemical reactions. Let $L_{\max}$ denote the maximum reaction depth and $\theta$ the trainable parameters of the hierarchical policy. HRFlowNet computes action scores from $m_t$; when $\ell_t=L_{\max}$, all reaction actions are masked and only termination remains available.

For a non-source state, as illustrated in Figure~\ref{fig:architecture}(B), we use a Graph Transformer inspired by the molecular encoder of SynFlowNet~\cite{cretu2024synflownet} to encode $m_t$ into an initial query representation. At each decision level, candidates are scored and normalized by an independent masked softmax. After a reaction action or cluster is selected, a multilayer perceptron (MLP) processes its representation and conditions the next-level query through feature-wise linear modulation (FiLM)~\cite{perez2018film}. Reaction actions, role-specific clusters, and individual BBs are represented by concatenated reactant-role and product SMARTS encodings, the mean unified feature of cluster members, and the corresponding BB feature, respectively, as shown in Figure~\ref{fig:architecture}(C).

Generation starts from the source state $s_{\emptyset}=\emptyset$, represented by a learned source embedding. Here, $\mathcal{C}_{\mathrm{all}}$ is the disjoint union of all role-specific cluster sets, with reaction-role identities retained. The policy selects a cluster $c_0\in\mathcal{C}_{\mathrm{all}}$ and then an initial BB $b_0\in\mathcal{B}_{c_0}$, where $\mathcal{B}_c$ denotes the BBs in cluster $c$. For $a_{\mathrm{init}}=(c_0,b_0)$, the corresponding forward probability factorizes as follows:

\begin{equation}
P_F(a_{\mathrm{init}}\mid s_{\emptyset})
=
\pi_{\theta}^{\mathrm{cluster}}
(c_0\mid s_{\emptyset})
\pi_{\theta}^{\mathrm{BB}}
(b_0\mid s_{\emptyset},c_0).
\label{eq:initial_policy}
\end{equation}

This selection yields $s_0=(b_0,0)$. Selecting the same BB under different reaction roles constitutes distinct initial choices; the same role-based distinction applies to subsequent BB reactant choices. The initial role is retained to determine the reactant-role candidates for the first reaction.

For a non-source state $s_t$, let $\mathcal{R}_{\mathrm{bi}}(s_t)$ and $\mathcal{U}(s_t)$ denote the bimolecular and unimolecular reaction actions, respectively, remaining after chemical-applicability and reaction-depth masking. A bimolecular reaction action is defined by a reaction template together with the reactant role assigned to the current molecule; this assignment determines the complementary role from which the second BB is selected. Given the roles matched by $m_t$, the precomputed role--template mask identifies chemically applicable template--role pairs and their complementary roles.

If $\mathcal{R}_{\mathrm{bi}}(s_t)\neq\emptyset$, the policy successively selects a bimolecular reaction action $r_t$, a cluster $c_t$ associated with its complementary role, and a leaf action $z_t$. Let $a_{\mathrm{stop}}$ denote termination. To enforce a minimum of one reaction, $a_{\mathrm{stop}}$ is masked when $\ell_t=0$. Accordingly, $z_t$ is selected from the following leaf-level candidate set:

\begin{equation}
z_t
\in
\mathcal{B}_{c_t}
\sqcup
\mathcal{U}(s_t)
\sqcup
\{a_{\mathrm{stop}}\}.
\label{eq:leaf_action_set}
\end{equation}

Selecting a BB executes the reaction specified by the chosen bimolecular action, while selecting a unimolecular action applies the selected unimolecular reaction instead. Either reaction increments $\ell_t$ by one, whereas $a_{\mathrm{stop}}$ terminates the trajectory. Placing unimolecular reactions and termination in the same leaf-level softmax as BB choices allows them to compete with complete BB-specific bimolecular actions, mitigating the imbalance caused by the large number of bimolecular leaves.

When $\mathcal{R}_{\mathrm{bi}}(s_t)\neq\emptyset$, these three decisions form the macro-action $a_t=(r_t,c_t,z_t)$, whose forward probability factorizes as follows:

\begin{equation}
\begin{aligned}
P_F(a_t\mid s_t)
&=
\pi_{\theta}^{\mathrm{rxn}}(r_t\mid m_t)
\\
&\quad\cdot
\pi_{\theta}^{\mathrm{cluster}}(c_t\mid m_t,r_t)
\\
&\quad\cdot
\pi_{\theta}^{\mathrm{leaf}}(z_t\mid m_t,r_t,c_t).
\end{aligned}
\label{eq:hierarchical_forward_policy}
\end{equation}

If $\mathcal{R}_{\mathrm{bi}}(s_t)=\emptyset$, the reaction and cluster selections are skipped, and the macro-action reduces to $a_t=z_t$, where $z_t\in\mathcal{U}(s_t)\sqcup\{a_{\mathrm{stop}}\}$ and $P_F(a_t\mid s_t)=\pi_{\theta}^{\mathrm{leaf}}(z_t\mid m_t)$.

The internal decisions form a single macro-action, and the molecular state is updated only after the leaf action is selected. We apply the TB objective in Equation~\ref{eq:tb} to these macro-action trajectories, with a fixed full-path backward factor $1/N_{\mathrm{rev}}(m)$. Here, $N_{\mathrm{rev}}(m)$ counts the enumerated complete reverse routes for terminal molecule $m$. The reverse-route count approximates labelled forward-path multiplicity; equivalent macro-actions retain distinct labels (see the supplementary material in the extended version of this paper).

\subsection{Reaction-Depth-Aware Reward}
\label{subsec:reward}

In reaction-driven generation, the number of reachable terminal states can
grow rapidly with reaction depth. Even when individual terminal states at
different depths receive comparable rewards, a continuation branch leading to
more terminal states at greater depth can receive greater aggregate probability
mass. This can favor continuation and thus longer trajectories without
explicitly assigning lower rewards to molecules reached by shorter
trajectories.

\begin{figure}[!t]
    \centering
    \includegraphics[width=\columnwidth]{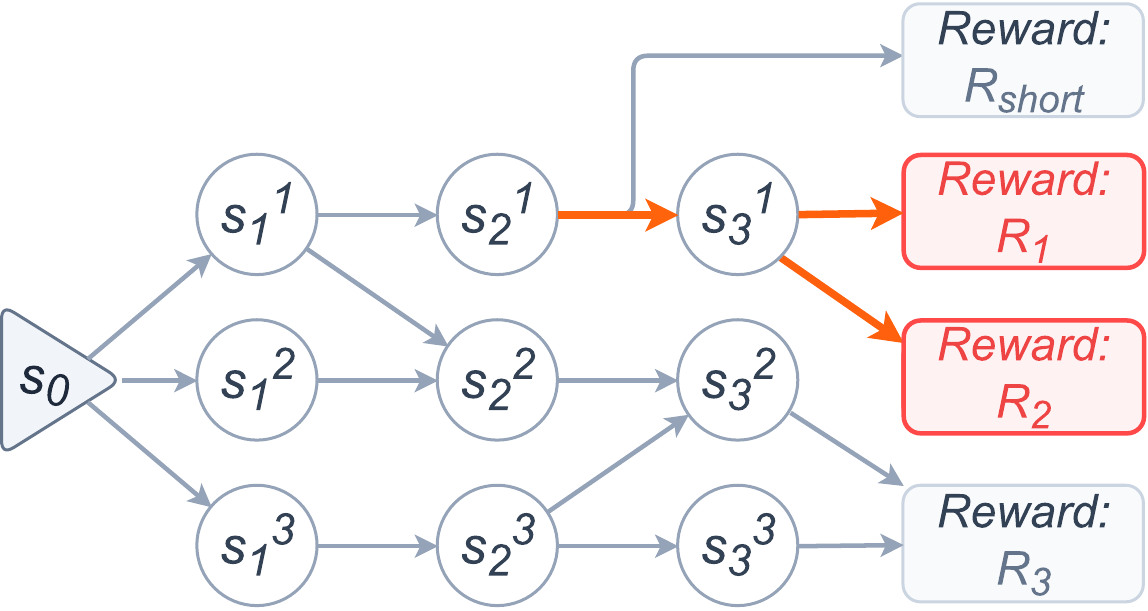}
    \caption{
    Simplified state graph illustrating aggregate terminal flow across
    reaction depths. From $s_2^1$, the orange branch continues toward terminal
    rewards $R_1$ and $R_2$, whereas the gray upper branch terminates
    immediately with $R_{\mathrm{short}}$, as analyzed in
    Equation~\ref{eq:local_branch_probabilities}.
    }
    \label{fig:reward_bias}
\end{figure}

Figure~\ref{fig:reward_bias} illustrates this effect using a simplified local
tree. At the highlighted intermediate state $s=s_2^1$, exact flow matching in
this local tree yields the following branch probabilities:

\begin{equation}
\begin{aligned}
P_F(a_{\mathrm{deep}}\mid s)
&=
\frac{R_1+R_2}{R_{\mathrm{sum}}},
\\
P_F(a_{\mathrm{stop}}\mid s)
&=
\frac{R_{\mathrm{short}}}{R_{\mathrm{sum}}},
\end{aligned}
\label{eq:local_branch_probabilities}
\end{equation}

where
$R_{\mathrm{sum}}=R_{\mathrm{short}}+R_1+R_2$.
Thus, continuation is favored whenever
$R_1+R_2>R_{\mathrm{short}}$.

Reaction depth alone does not determine experimental synthesizability.
However, prior work has related synthetic complexity to the number or
difficulty of the transformations required to obtain a molecule
\cite{gao2020synthesizability,coley2018scscore,kim2023dfrscore}. We therefore
use reaction depth only as a coarse proxy for route complexity.

Let $\tau$ be a complete macro-action trajectory terminating at molecule
$m(\tau)$, and let $\ell(\tau)$ be its number of executed chemical reactions.
The initial BB selection, internal hierarchical sub-decisions, and termination
action do not contribute to $\ell(\tau)$. Given a positive base property reward
$R_{\mathrm{base}}(m(\tau))$, we define the route-conditioned reward as
follows:

\begin{equation}
R_{\gamma}(\tau)
=
R_{\mathrm{base}}(m(\tau))
\gamma_{\mathrm{step}}^{\ell(\tau)}.
\label{eq:reaction_depth_reward}
\end{equation}

Here, $\gamma_{\mathrm{step}}\in(0,1]$ is the reaction-depth discount
factor. Routes of different lengths terminating at the same molecule may
therefore receive different rewards. The terminal object is molecule $m$.
Our TB objective targets a molecule-level weighting proportional to the sum
of TB rewards over all labelled forward paths to $m$, multiplied by
$1/N_{\mathrm{rev}}(m)$; the derivation is given in the supplementary material.
When $\gamma_{\mathrm{step}}=1$, the base reward is unchanged; when
$\gamma_{\mathrm{step}}<1$, longer routes are exponentially discounted.
This favors shorter generation routes while preserving the property
signal, with the aim of improving retrosynthetic recoverability rather than
guaranteeing experimental synthesizability.

\begin{table*}[!t]
\centering
\begingroup
\small
\setlength{\tabcolsep}{3.2pt}
\begin{tabular*}{\textwidth}{@{\extracolsep{\fill}}lccccc@{}}
\toprule
\textbf{Model} & \textbf{ALDH1} & \textbf{ADRB2} & \textbf{ESR\_ago} & \textbf{ESR\_antago} & \textbf{FEN1} \\
\midrule
FragGFN
& $\mathbf{-12.53 \pm 0.03}$
& $-12.04 \pm 0.52$
& \underline{$-12.06 \pm 0.19$}
& $\mathbf{-11.72 \pm 0.04}$
& $\mathbf{-8.55 \pm 0.06}$ \\
FragGFN+SA
& \underline{$-12.18 \pm 0.08$}
& $\mathbf{-12.20 \pm 0.35}$
& $-11.61 \pm 0.09$
& $-11.53 \pm 0.05$
& $-8.24 \pm 0.06$ \\
SynFlowNet
& $-10.13 \pm 0.14$
& $-11.04 \pm 0.28$
& $-10.61 \pm 0.41$
& $-9.82 \pm 0.48$
& $-7.61 \pm 0.50$ \\
RGFN
& $-11.04 \pm 0.35$
& $-10.62 \pm 0.04$
& $-10.76 \pm 0.20$
& $-10.39 \pm 0.22$
& $-7.87 \pm 0.04$ \\
RxnFlow
& $-11.51 \pm 0.04$
& $-11.50 \pm 0.04$
& $-11.18 \pm 0.04$
& $-10.99 \pm 0.02$
& $-7.89 \pm 0.03$ \\
\midrule
HRFlowNet
& $-12.11 \pm 0.06$
& \underline{$-12.13 \pm 0.05$}
& $\mathbf{-12.22 \pm 0.06}$
& \underline{$-11.65 \pm 0.05$}
& \underline{$-8.28 \pm 0.02$} \\
\bottomrule
\end{tabular*}
\endgroup

\caption{Average Vina score ($\mathrm{kcal/mol}$, $\downarrow$) on the docking-selected top-100 molecules. Mean $\pm$ standard deviation over four runs. The best results are shown in bold, and the second-best are underlined.}
\label{tab:docking_results}

\begingroup
\small
\setlength{\tabcolsep}{3.2pt}
\begin{tabular*}{\textwidth}{@{\extracolsep{\fill}}lccccc@{}}
\toprule
\textbf{Model} & \textbf{ALDH1} & \textbf{ADRB2} & \textbf{ESR\_ago} & \textbf{ESR\_antago} & \textbf{FEN1} \\
\midrule
FragGFN
& $0.0 \pm 0.0$
& $3.8 \pm 7.5$
& $0.0 \pm 0.0$
& $0.0 \pm 0.0$
& $0.0 \pm 0.0$ \\
FragGFN+SA
& $1.8 \pm 0.5$
& $24.5 \pm 13.8$
& $5.8 \pm 7.0$
& $1.2 \pm 1.5$
& $0.2 \pm 0.5$ \\
SynFlowNet
& $49.2 \pm 10.9$
& $54.0 \pm 25.0$
& $57.2 \pm 25.5$
& $51.5 \pm 14.8$
& $\mathbf{69.8 \pm 17.2}$ \\
RGFN
& $41.2 \pm 19.3$
& $47.5 \pm 9.7$
& $39.5 \pm 15.1$
& $46.5 \pm 18.9$
& $22.5 \pm 7.0$ \\
RxnFlow
& \underline{$50.2 \pm 3.0$}
& $\mathbf{63.8 \pm 2.2}$
& $\mathbf{78.2 \pm 9.5}$
& \underline{$60.5 \pm 4.4$}
& $63.2 \pm 6.3$ \\
\midrule
HRFlowNet
& $\mathbf{59.0 \pm 7.3}$
& \underline{$57.5 \pm 12.0$}
& $\mathbf{78.2 \pm 12.3}$
& $\mathbf{78.5 \pm 8.1}$
& \underline{$64.5 \pm 4.4$} \\
\bottomrule
\end{tabular*}
\endgroup

\caption{AiZynthFinder planning success rate (\%, $\uparrow$) on the docking-selected top-100 molecules. Mean $\pm$ standard deviation over four runs. The best results are shown in bold, and the second-best are underlined.}
\label{tab:synth_results}

\begingroup
\small
\setlength{\tabcolsep}{3.2pt}
\begin{tabular*}{\textwidth}{@{\extracolsep{\fill}}lccccc@{}}
\toprule
\textbf{Model} & \textbf{ALDH1} & \textbf{ADRB2} & \textbf{ESR\_ago} & \textbf{ESR\_antago} & \textbf{FEN1} \\
\midrule
FragGFN
& $-$
& $3.33^*$
& $-$
& $-$
& $-$ \\
FragGFN+SA
& $2.62 \pm 0.75$
& $3.74 \pm 0.22$
& $3.12 \pm 0.59$
& $2.83 \pm 0.24$
& $2.00^*$ \\
SynFlowNet
& $1.57 \pm 0.18$
& $1.43 \pm 0.18$
& $1.53 \pm 0.33$
& $1.64 \pm 0.26$
& $1.54 \pm 0.23$ \\
RGFN
& \underline{$1.48 \pm 0.06$}
& \underline{$1.37 \pm 0.14$}
& $1.39 \pm 0.16$
& $1.54 \pm 0.19$
& $1.68 \pm 0.18$ \\
RxnFlow
& $1.57 \pm 0.15$
& $1.41 \pm 0.02$
& \underline{$1.18 \pm 0.03$}
& \underline{$1.46 \pm 0.20$}
& \underline{$1.45 \pm 0.12$} \\
\midrule
HRFlowNet
& $\mathbf{1.27 \pm 0.10}$
& $\mathbf{1.29 \pm 0.04}$
& $\mathbf{1.11 \pm 0.04}$
& $\mathbf{1.17 \pm 0.06}$
& $\mathbf{1.20 \pm 0.08}$ \\
\bottomrule
\end{tabular*}
\endgroup

\caption{Planned retrosynthetic steps ($\downarrow$). Mean $\pm$ standard deviation across runs containing at least one successful plan; ``--'' denotes no successful route and $^*$ a single such run. The best results are shown in bold, and the second-best are underlined.}
\label{tab:steps_results}
\end{table*}

\section{Experiments}
\subsection{Experimental Setup}
\label{subsec:exp_setup}

We use the December 2025 snapshot of the Building Blocks Stock from the Enamine Comprehensive Catalog as the initial BB pool. We retain molecules that are RDKit-readable, contain only atoms from
$\{\mathrm{B},\mathrm{C},\mathrm{N},\mathrm{O},\mathrm{F},\mathrm{P},
\mathrm{S},\mathrm{Cl},\mathrm{Br},\mathrm{I}\}$,
match at least one reaction role, and permit successful computation of the Morgan, MACCS, and physicochemical features used for clustering. After preprocessing, the resulting library contains $1{,}491{,}685$ BBs.

The reaction space comprises $71$ templates adopted from SynFlowNet
\cite{cretu2024synflownet}, including $58$ bimolecular and $13$ unimolecular templates. Parsing and merging identical reactant SMARTS patterns as described in
Section~\ref{subsec:clustering} yields $104$ unique reaction roles. The
retained BBs are assigned to one or more corresponding role sets through
reactant SMARTS matching. We set $K_{\max}=1{,}500$, resulting in $10{,}042$
role-specific feature clusters used by the hierarchical policy of HRFlowNet.

We implement HRFlowNet by extending
\texttt{torchgfn}~\cite{viviano2026torchgfn} with the molecular environment,
hierarchical policy, and reward design described above.

\subsection{Target Docking Optimization Task}
\label{subsec:docking_task}
\subsubsection{Task Setup and Baselines}

We select five protein targets from LIT-PCBA: ALDH1, ADRB2, ESR\_ago,
ESR\_antago, and FEN1~\cite{tran2020lit}. Uni-Dock~\cite{yu2023uni}, using
the Vina scoring function~\cite{trott2010autodock}, computes the docking score
$V_{\mathrm{vina}}(m)$ for each generated molecule. For HRFlowNet, we define
the base multi-objective reward as follows:
\begin{equation}
R_{\mathrm{base}}(m\mid\mathbf{w})
=
w_{\mathrm{qed}}\operatorname{QED}(m)
-
0.1w_{\mathrm{vina}}V_{\mathrm{vina}}(m),
\label{eq:base_reward}
\end{equation}

where $\mathbf{w}=(w_{\mathrm{qed}},w_{\mathrm{vina}})$ is independently
sampled for each trajectory from $\operatorname{Dirichlet}(0.5,0.5)$.
Following conditional multi-objective GFlowNet training
~\cite{pmlr-v202-jain23a}, TB uses
$R_{\gamma}(\tau\mid\mathbf{w})^{\beta}$; the policy and learned log-normalizer
are conditioned on $\mathbf{w}$ and the inverse temperature $\beta$, with
these dependencies omitted for brevity. The factor $-0.1$ converts the
typically negative Vina score into a positive component comparable in scale
to QED. Only successfully docked molecules with $V_{\mathrm{vina}}<0$ use
Equation~\ref{eq:base_reward}; invalid conformers, docking failures, and
nonnegative parsed scores are assigned a fixed final TB log-reward of
$-100$ after inverse-temperature scaling. We instantiate $R_{\mathrm{base}}(m(\tau))$ in
Equation~\ref{eq:reaction_depth_reward} with
$R_{\mathrm{base}}(m(\tau)\mid\mathbf{w})$ and use
$\gamma_{\mathrm{step}}=0.6$ unless otherwise specified.

For the ADRB2 BB-library scaling study, we randomly subsample the preprocessed
$1.49$M-BB pool to construct $7$K, $50$K, $200$K, and $750$K libraries,
rebuilding the role-specific hierarchy at each size. All four runs at a given
size use the same sampled BB subset.

For the direct full-library comparison, HRFlowNet and RxnFlow use the same
batch size and number of training iterations. Across all methods, targets,
and runs, we request $64{,}000$ generation attempts. Only unique, RDKit-valid
terminal molecules with successful Uni-Dock scores are retained for downstream
selection; all requested attempts, including invalid or docking-failed outputs,
count toward the budget. We greedily construct a Vina-ranked top-100 set, requiring
    $\operatorname{QED}(m)>0.5$ and a minimum Morgan--Tanimoto distance greater
than $0.5$ from the selected set $\mathcal{S}$. Tables~\ref{tab:docking_results}--\ref{tab:steps_results} use this set. For the
late-training pool (iterations $600$--$999$), Unique Valid Yield (UVY) is the
number of distinct RDKit-valid molecules first discovered and successfully
scored by Uni-Dock, divided by $25{,}600$ generation attempts. Internal
Diversity (IntDiv) is one minus the mean pairwise Morgan--Tanimoto similarity,
averaged over five $1{,}000$-molecule subsamples per run. The target-guided experiments reported here use four runs.

\begin{figure*}[!t]
    \centering
    \includegraphics[width=0.96\textwidth]{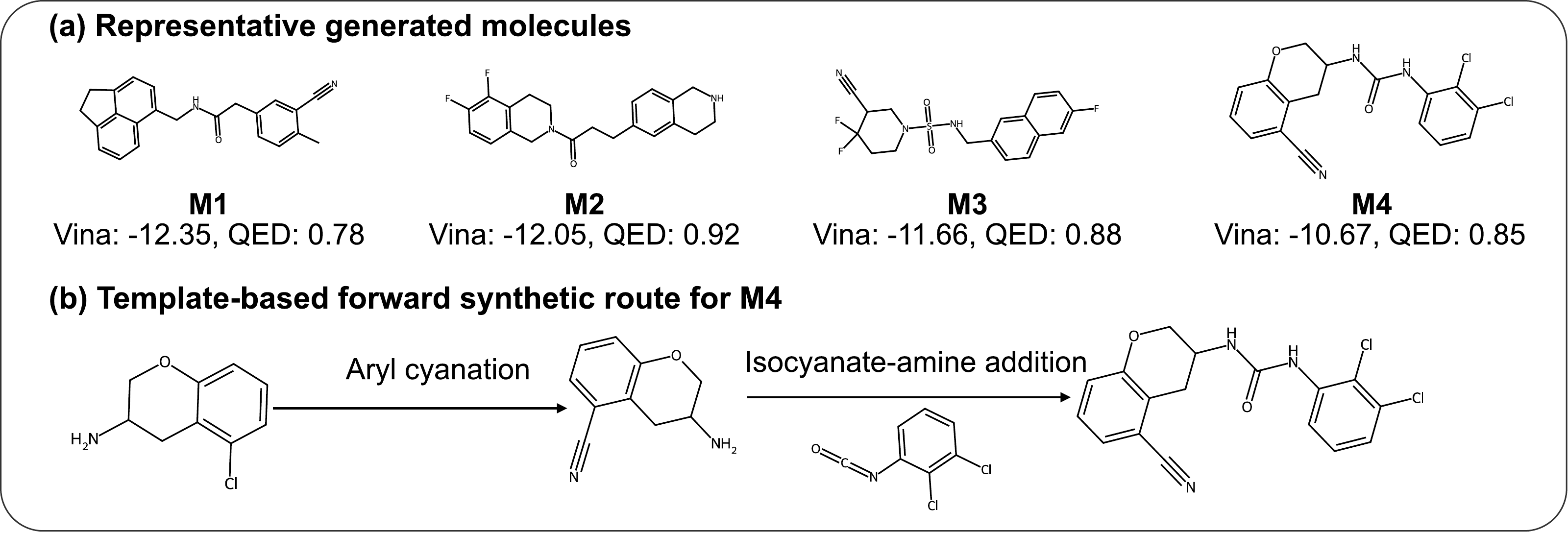}
    \caption{
    Representative ADRB2 molecules and an explicit two-step forward route.
    \textbf{(a)} Four HRFlowNet outputs with Vina scores ($\mathrm{kcal/mol}$)
    and QED values. \textbf{(b)} Recorded construction of M4 by aryl cyanation
    and isocyanate--amine addition.
    }
    \label{fig:adrb2_case}
\end{figure*}

The baselines share QED and $-0.1V_{\mathrm{vina}}$ as target-property
components while retaining their native reward constructions, auxiliary
objectives, and other model-specific settings:

\begin{itemize}
    \item \textbf{SynFlowNet and RGFN.}
    SynFlowNet~\cite{cretu2025synflownet} retains its official $105$ reaction
    templates. For RGFN~\cite{koziarski2024rgfn}, we use the authors' released
    implementation and replace its reaction and BB data with our $71$-template
    reaction space and the shared $7{,}000$-BB subset used for SynFlowNet and
    RGFN. Both models allow one to four reactions.

    \item \textbf{RxnFlow.}
    We use the official \texttt{paper-code} implementation from the RxnFlow
    repository~\cite{seo2025generative}, with the same protein targets, full
    BB library, one-to-three-reaction setting, and metric protocol as
    HRFlowNet, while retaining its native reward transformations and other
    model-specific components.

    \item \textbf{FragGFN and FragGFN+SA.}
    FragGFN~\cite{bengio2021flow} uses fragment-level actions without explicit
    reaction constraints; FragGFN+SA additionally includes the SA score as a
    synthesis-related objective.
\end{itemize}

RxnFlow is the most directly matched full-library reaction-driven baseline.

For retrosynthetic evaluation, all methods use identical AiZynthFinder
settings and the same stock constructed from the complete preprocessed
$1.49$M-BB library~\cite{genheden2020aizynthfinder}. Planning succeeds when a
complete route to the predefined stock is found; detailed settings are
provided in the supplementary material.

\begin{table}[h]
\centering
\begingroup
\small
\setlength{\tabcolsep}{1.6pt}
\begin{tabular*}{\columnwidth}{@{\extracolsep{\fill}}lccc@{}}
\toprule
\textbf{BB library}
& \textbf{Vina} $\downarrow$
& \textbf{UVY (\%)} $\uparrow$
& \textbf{IntDiv} $\uparrow$ \\
\midrule
$7$K
& $-11.795 \pm 0.026$
& $29.69 \pm 4.19$
& $0.854 \pm 0.005$ \\

$50$K
& $-12.268 \pm 0.061$
& $76.59 \pm 4.41$
& $0.858 \pm 0.005$ \\

$200$K
& $\mathbf{-12.318 \pm 0.145}$
& $97.95 \pm 0.70$
& $0.865 \pm 0.006$ \\

$750$K
& $-12.310 \pm 0.131$
& $\mathbf{98.91 \pm 0.33}$
& $\mathbf{0.867 \pm 0.003}$ \\

$1.49$M
& $-12.128 \pm 0.053$
& $98.55 \pm 0.41$
& $0.862 \pm 0.004$ \\
\bottomrule
\end{tabular*}
\endgroup
\caption{
ADRB2 BB-library sensitivity (mean $\pm$ standard deviation over four runs).
Vina uses the diversity-constrained top-100; UVY and IntDiv use the
late-training pool. Best results are in bold.
}
\label{tab:bb_scaling}
\end{table}

\begin{table}[!t]
\centering
\begingroup
\small
\setlength{\tabcolsep}{1.6pt}
\begin{tabular*}{\columnwidth}{@{\extracolsep{\fill}}lcccc@{}}
\toprule
$\gamma_{\mathrm{step}}$
& $S_{\mathrm{prop}}\uparrow$
& Gen.\ depth
& IntDiv $\uparrow$
& Plan.\ (\%) $\uparrow$ \\
\midrule
$1.0$
& $1.360$
& $2.72$
& $\mathbf{0.860}$
& $21.7$ \\

$0.8$
& $1.475$
& $1.45$
& $\mathbf{0.860}$
& $53.3$ \\

$0.7$
& $1.524$
& $1.16$
& $0.857$
& $65.2$ \\

$0.6^\dagger$
& $\mathbf{1.535}$
& $1.06$
& $0.857$
& $\mathbf{70.6}$ \\

$0.5$
& $1.516$
& $1.04$
& $0.858$
& $67.9$ \\
\bottomrule
\end{tabular*}
\endgroup
\caption{
Reaction-depth discount sensitivity, macro-averaged over five targets and four
runs. Here,
$S_{\mathrm{prop}}(m)=\operatorname{QED}(m)-0.1V_{\mathrm{vina}}(m)$.
Gen.\ depth, IntDiv, and Plan.\ denote mean generation depth, Morgan
internal diversity, and planning success. Best results are bold;
$\dagger$ denotes the default.
}
\label{tab:gamma_sensitivity}
\end{table}

\begin{figure*}[!t]
    \centering
    \includegraphics[width=\textwidth]
    {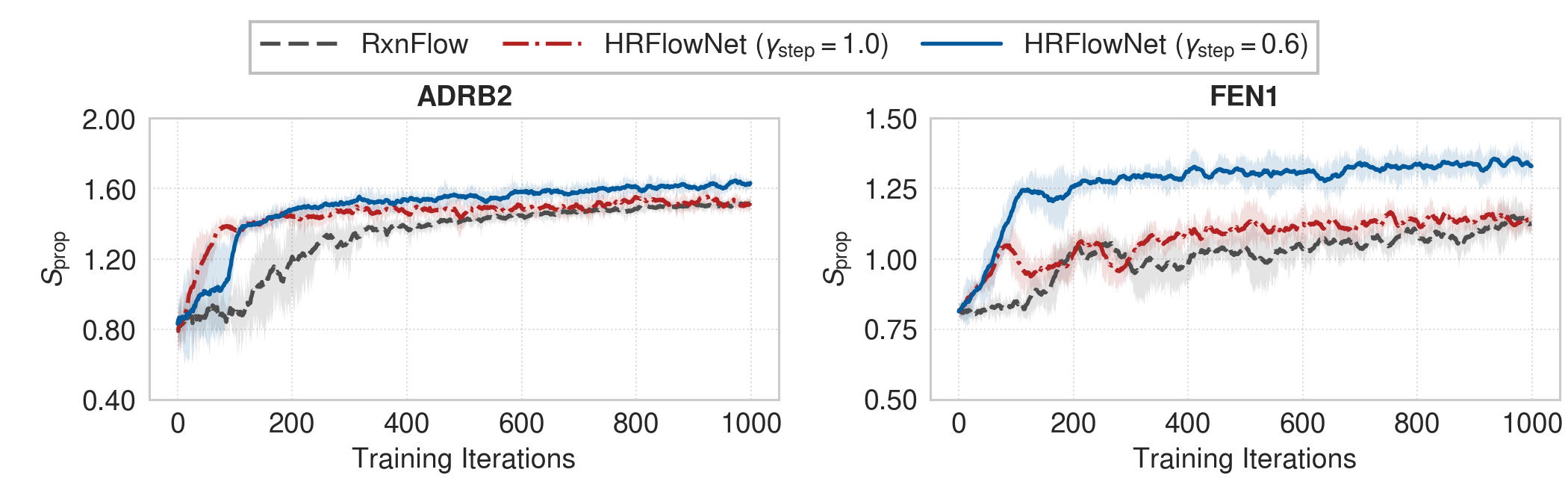}
    \caption{
    Training curves of $S_{\mathrm{prop}}$ for RxnFlow and HRFlowNet
    ($\gamma_{\mathrm{step}}\in\{1.0,0.6\}$; default: $0.6$). Lines show the mean smoothed
    by an exponentially weighted moving average (EWMA; $\alpha=0.2$), and shading shows one standard
    deviation across four runs at each iteration.
    }
    \label{fig:reward_curves}
\end{figure*}

\begin{table*}[!t]
\centering
\begingroup
\small
\setlength{\tabcolsep}{3.0pt}
\begin{tabular*}{\textwidth}{@{\extracolsep{\fill}}ccccccc@{}}
\toprule
\textbf{Exact Reactions ($\ell$)}
& \textbf{Random}
& \textbf{ALDH1}
& \textbf{ADRB2}
& \textbf{ESR\_ago}
& \textbf{ESR\_antago}
& \textbf{FEN1} \\
\midrule
$1$
& $\mathbf{47.75}$
& $\mathbf{45.25 \pm 13.96}$
& $17.25 \pm 3.95$
& $\mathbf{44.75 \pm 11.95}$
& $\mathbf{43.00 \pm 5.10}$
& $33.00 \pm 6.48$ \\

$2$
& $11.25$
& $19.50 \pm 12.82$
& $\mathbf{29.75 \pm 6.13}$
& $29.75 \pm 13.33$
& $35.75 \pm 9.00$
& $\mathbf{44.25 \pm 10.78}$ \\

$3$
& $2.25$
& $19.50 \pm 2.65$
& $13.00 \pm 1.41$
& $16.00 \pm 3.16$
& $23.00 \pm 4.76$
& $24.25 \pm 7.63$ \\

$4$
& $0.50$
& $8.50 \pm 0.58$
& $8.75 \pm 2.75$
& $6.75 \pm 3.30$
& $8.00 \pm 3.56$
& $8.75 \pm 6.70$ \\
\bottomrule
\end{tabular*}
\endgroup
\caption{AiZynthFinder planning success (\%, $\uparrow$) at fixed reaction
    counts. Random: $400$ molecules/count; target-driven: mean $\pm$ standard
deviation over four runs ($100$ unique molecules/run after iteration $600$).
Column bests are bold.}
\label{tab:step_analysis}
\end{table*}

\subsubsection{Results and Discussion}

Tables~\ref{tab:docking_results}--\ref{tab:steps_results} report Vina scores,
AiZynthFinder planning success, and planned retrosynthetic route lengths
across the five targets.

\textbf{Docking and retrosynthetic recoverability.}
Fragment-based models achieve competitive docking scores but generally lower
AiZynthFinder planning success under the shared setup; the stronger planning
performance of reaction-driven methods is consistent with construction from
predefined reactions and BBs.

In the direct full-library comparison, HRFlowNet improves the macro-averaged
Vina score over RxnFlow by $0.66~\mathrm{kcal/mol}$ while maintaining
comparable overall planning success ($67.5\%$ versus $63.2\%$). It matches or
exceeds RxnFlow on four of five targets in planning success and yields shorter
planned routes on all five. Table~\ref{tab:steps_results} reports the number of steps in successful AiZynthFinder plans, rather than the number of reactions executed during generation.

Additional reward-matched comparisons and computational costs are reported in the supplementary material.

Figure~\ref{fig:adrb2_case} shows four RDKit-valid, structurally varied ADRB2 candidates with their Vina and QED values, alongside M4's recorded two-step construction route.

\textbf{Sensitivity to BB-library size.}
HRFlowNet yields a complete diversity-constrained top-100 set at every
evaluated BB-library size (Table~\ref{tab:bb_scaling}). UVY rises sharply
through $200$K and then plateaus near $99\%$ under the fixed generation
budget; IntDiv remains high. Vina is non-monotonic, with its best mean at
$200$K and competitive performance at $1.49$M. Larger libraries therefore
broaden late-training discovery without guaranteeing better docking.

\textbf{Reaction-depth discount ablation and sensitivity.}
To assess both the contribution of the reaction-depth discount and its
sensitivity, we train HRFlowNet with
$\gamma_{\mathrm{step}}\in\{1.0,0.8,0.7,0.6,0.5\}$ while holding all other
settings fixed; $\gamma_{\mathrm{step}}=1$ removes the discount. For each
target, setting, and run, $S_{\mathrm{prop}}$ and generation depth are
averaged over unique, successfully scored molecules from iterations
$600$--$999$. IntDiv follows the same five-subsample protocol above, while
planning success uses $100$ randomly sampled unique molecules from the same
pool. Table~\ref{tab:gamma_sensitivity} reports macro-averages of five target
means, each computed over four runs.

Table~\ref{tab:gamma_sensitivity} shows that removing the depth discount
($\gamma_{\mathrm{step}}=1$) increases mean generation depth to $2.72$ and
reduces planning success to $21.7\%$. Among the discounted settings,
$\gamma_{\mathrm{step}}=0.6$ achieves the highest observed macro-averaged
$S_{\mathrm{prop}}$ and planning success, while IntDiv remains stable across
all settings ($0.857$--$0.860$). A stronger discount at
$\gamma_{\mathrm{step}}=0.5$ reduces mean depth only marginally
($1.06$ to $1.04$) while lowering both property score and planning success,
making $0.6$ the best observed trade-off.

\textbf{Training convergence.}
Figure~\ref{fig:reward_curves} shows that the default
$\gamma_{\mathrm{step}}=0.6$ attains the highest final
$S_{\mathrm{prop}}$ on both displayed targets. The advantage is modest on
ADRB2 but larger and persistent on FEN1.

\subsection{Reaction Depth and Retrosynthetic Recoverability}
\label{subsec:step_correlation}

We evaluate exact reaction counts $\ell\in\{1,2,3,4\}$, with $\ell=4$
extending the main one-to-three-reaction benchmark. We compare the
supplementary random policy ($400$ molecules per $\ell$) with target-driven
models for each target--depth pair. Each of four runs contributes $100$ unique
post-iteration-$600$ molecules without docking-based top-$k$ filtering.

Table~\ref{tab:step_analysis} shows that random-policy planning success falls
from $47.75\%$ at $\ell=1$ to $0.50\%$ at $\ell=4$. The target-driven
five-target mean similarly falls from $36.65\%$ to $31.80\%$, $19.15\%$, and
$8.15\%$, although ADRB2 and FEN1 peak at $\ell=2$. The overall decline
supports reaction depth as a coarse route-complexity proxy.

\section{Conclusion}

HRFlowNet combines hierarchical million-scale BB selection with
reaction-depth reward shaping. Across five targets, it improves macro-averaged Vina over
RxnFlow by $0.66~\mathrm{kcal/mol}$ with comparable AiZynthFinder planning
success. Fixed-depth results support reaction depth as a coarse
route-complexity proxy.

\section*{Acknowledgments}
This work was supported by the Prevention and Control of Emerging and Major Infectious Diseases-National Science and Technology Major Project (Project No. 2025ZD01904100), the National Natural Science Foundation of China (Grant No. 62602029), Beijing Natural Science Foundation (Grant No. L244009), and the National Natural Science Foundation of China (Grant No. 62271456).
AI tools were used for grammar checking and language polishing.

\bibliography{kdd_references}

\begin{thebibliography}{41}
\providecommand{\natexlab}[1]{#1}

\bibitem[{Bengio et~al.(2021)Bengio, Jain, Korablyov, Precup, and
  Bengio}]{bengio2021flow}
Bengio, E.; Jain, M.; Korablyov, M.; Precup, D.; and Bengio, Y. 2021.
\newblock Flow network based generative models for non-iterative diverse
  candidate generation.
\newblock In \emph{Advances in Neural Information Processing Systems},
  volume~34, 27381--27394.

\bibitem[{Bengio et~al.(2023)Bengio, Lahlou, Deleu, Hu, Tiwari, and
  Bengio}]{bengio2023gflownet}
Bengio, Y.; Lahlou, S.; Deleu, T.; Hu, E.~J.; Tiwari, M.; and Bengio, E. 2023.
\newblock {GFlowNet} foundations.
\newblock \emph{Journal of Machine Learning Research}, 24(210): 1--55.

\bibitem[{Bickerton et~al.(2012)Bickerton, Paolini, Besnard, Muresan, and
  Hopkins}]{bickerton2012quantifying}
Bickerton, G.~R.; Paolini, G.~V.; Besnard, J.; Muresan, S.; and Hopkins, A.~L.
  2012.
\newblock Quantifying the chemical beauty of drugs.
\newblock \emph{Nature Chemistry}, 4(2): 90--98.

\bibitem[{Bradshaw et~al.(2019)Bradshaw, Paige, Kusner, Segler, and
  Hern{\'a}ndez-Lobato}]{bradshaw2019model}
Bradshaw, J.; Paige, B.; Kusner, M.~J.; Segler, M.; and Hern{\'a}ndez-Lobato,
  J.~M. 2019.
\newblock A model to search for synthesizable molecules.
\newblock In \emph{Advances in Neural Information Processing Systems},
  volume~32, 7905--7917.

\bibitem[{Bradshaw et~al.(2020)Bradshaw, Paige, Kusner, Segler, and
  Hern{\'a}ndez-Lobato}]{bradshaw2020barking}
Bradshaw, J.; Paige, B.; Kusner, M.~J.; Segler, M.; and Hern{\'a}ndez-Lobato,
  J.~M. 2020.
\newblock Barking up the right tree: An approach to search over molecule
  synthesis {DAGs}.
\newblock In \emph{Advances in Neural Information Processing Systems},
  volume~33, 6852--6866.

\bibitem[{Button et~al.(2019)Button, Merk, Hiss, and
  Schneider}]{button2019automated}
Button, A.; Merk, D.; Hiss, J.~A.; and Schneider, G. 2019.
\newblock Automated de novo molecular design by hybrid machine intelligence and
  rule-driven chemical synthesis.
\newblock \emph{Nature Machine Intelligence}, 1(7): 307--315.

\bibitem[{Coley et~al.(2018)Coley, Rogers, Green, and
  Jensen}]{coley2018scscore}
Coley, C.~W.; Rogers, L.; Green, W.~H.; and Jensen, K.~F. 2018.
\newblock {SCScore}: Synthetic complexity learned from a reaction corpus.
\newblock \emph{Journal of Chemical Information and Modeling}, 58(2): 252--261.

\bibitem[{Cretu et~al.(2025)Cretu, Harris, Igashov, Schneuing, Segler, Correia,
  Roy, Bengio, and Lio}]{cretu2025synflownet}
Cretu, M.; Harris, C.; Igashov, I.; Schneuing, A.; Segler, M.; Correia, B.;
  Roy, J.; Bengio, E.; and Lio, P. 2025.
\newblock {SynFlowNet}: Design of diverse and novel molecules with synthesis
  constraints.
\newblock In \emph{International Conference on Learning Representations}.

\bibitem[{Cretu et~al.(2024)Cretu, Harris, Roy, Bengio, and
  Lio}]{cretu2024synflownet}
Cretu, M.; Harris, C.; Roy, J.; Bengio, E.; and Lio, P. 2024.
\newblock {SynFlowNet}: Towards molecule design with guaranteed synthesis
  pathways.
\newblock In \emph{ICLR Workshop on Generative and Experimental Perspectives
  for Biomolecular Design}.

\bibitem[{Durant et~al.(2002)Durant, Leland, Henry, and
  Nourse}]{durant2002reoptimization}
Durant, J.~L.; Leland, B.~A.; Henry, D.~R.; and Nourse, J.~G. 2002.
\newblock Reoptimization of {MDL} keys for use in drug discovery.
\newblock \emph{Journal of Chemical Information and Computer Sciences}, 42(6):
  1273--1280.

\bibitem[{Ertl and Schuffenhauer(2009)}]{ertl2009estimation}
Ertl, P.; and Schuffenhauer, A. 2009.
\newblock Estimation of synthetic accessibility score of drug-like molecules
  based on molecular complexity and fragment contributions.
\newblock \emph{Journal of Cheminformatics}, 1(1): 8.

\bibitem[{Gai{\'n}ski et~al.(2025)Gai{\'n}ski, Boussif, Rekesh, Shevchuk,
  Parviz, Tyers, Batey, and Koziarski}]{gainski2025scalable}
Gai{\'n}ski, P.; Boussif, O.; Rekesh, A.; Shevchuk, D.; Parviz, A.; Tyers, M.;
  Batey, R.~A.; and Koziarski, M. 2025.
\newblock Scalable and Cost-Efficient de Novo Template-Based Molecular
  Generation.
\newblock In \emph{Advances in Neural Information Processing Systems},
  volume~38.

\bibitem[{Gao and Coley(2020)}]{gao2020synthesizability}
Gao, W.; and Coley, C.~W. 2020.
\newblock The synthesizability of molecules proposed by generative models.
\newblock \emph{Journal of Chemical Information and Modeling}, 60(12):
  5714--5723.

\bibitem[{Genheden et~al.(2020)Genheden, Thakkar, Chadimov{\'a}, Reymond,
  Engkvist, and Bjerrum}]{genheden2020aizynthfinder}
Genheden, S.; Thakkar, A.; Chadimov{\'a}, V.; Reymond, J.-L.; Engkvist, O.; and
  Bjerrum, E. 2020.
\newblock {AiZynthFinder}: A fast, robust and flexible open-source software for
  retrosynthetic planning.
\newblock \emph{Journal of Cheminformatics}, 12(1): 70.

\bibitem[{Graff, Shakhnovich, and Coley(2021)}]{graff2021accelerating}
Graff, D.~E.; Shakhnovich, E.~I.; and Coley, C.~W. 2021.
\newblock Accelerating high-throughput virtual screening through molecular
  pool-based active learning.
\newblock \emph{Chemical Science}, 12(22): 7866--7881.

\bibitem[{Guan et~al.(2023)Guan, Zhou, Yang, Bao, Peng, Ma, Liu, Wang, and
  Gu}]{guan2023decompdiff}
Guan, J.; Zhou, X.; Yang, Y.; Bao, Y.; Peng, J.; Ma, J.; Liu, Q.; Wang, L.; and
  Gu, Q. 2023.
\newblock {DecompDiff}: Diffusion models with decomposed priors for
  structure-based drug design.
\newblock In \emph{International Conference on Machine Learning}, volume 202,
  11827--11846.

\bibitem[{Hartenfeller et~al.(2012)Hartenfeller, Zettl, Walter, Rupp, Reisen,
  Proschak, Weggen, Stark, and Schneider}]{hartenfeller2012dogs}
Hartenfeller, M.; Zettl, H.; Walter, M.; Rupp, M.; Reisen, F.; Proschak, E.;
  Weggen, S.; Stark, H.; and Schneider, G. 2012.
\newblock {DOGS}: Reaction-driven de novo design of bioactive compounds.
\newblock \emph{PLoS Computational Biology}, 8(2): e1002380.

\bibitem[{Jain et~al.(2022)Jain, Bengio, Hern{\'a}ndez-Garc{\'i}a,
  Rector-Brooks, Dossou, Ekbote, Fu, Zhang, Kilgour, Zhang, Simine, Das, and
  Bengio}]{jain2022biological}
Jain, M.; Bengio, E.; Hern{\'a}ndez-Garc{\'i}a, A.; Rector-Brooks, J.; Dossou,
  B. F.~P.; Ekbote, C.~A.; Fu, J.; Zhang, T.; Kilgour, M.; Zhang, D.; Simine,
  L.; Das, P.; and Bengio, Y. 2022.
\newblock Biological sequence design with {GFlowNets}.
\newblock In \emph{International Conference on Machine Learning}, volume 162,
  9786--9801.

\bibitem[{Jain et~al.(2023)Jain, Raparthy, Hern{\'a}ndez-Garc{\'i}a,
  Rector-Brooks, Bengio, Miret, and Bengio}]{pmlr-v202-jain23a}
Jain, M.; Raparthy, S.~C.; Hern{\'a}ndez-Garc{\'i}a, A.; Rector-Brooks, J.;
  Bengio, Y.; Miret, S.; and Bengio, E. 2023.
\newblock Multi-objective {GFlowNets}.
\newblock In \emph{International Conference on Machine Learning}, volume 202 of
  \emph{Proceedings of Machine Learning Research}, 14631--14653.

\bibitem[{Kim et~al.(2024)Kim, Lee, Kim, Lim, and Kim}]{kim2023dfrscore}
Kim, H.; Lee, K.; Kim, C.; Lim, J.; and Kim, W.~Y. 2024.
\newblock {DFRscore}: Deep learning-based scoring of synthetic complexity with
  drug-focused retrosynthetic analysis for high-throughput virtual screening.
\newblock \emph{Journal of Chemical Information and Modeling}, 64(7):
  2432--2444.

\bibitem[{Koziarski et~al.(2024)Koziarski, Rekesh, Shevchuk, van~der Sloot,
  Gai{\'n}ski, Bengio, Liu, Tyers, and Batey}]{koziarski2024rgfn}
Koziarski, M.; Rekesh, A.; Shevchuk, D.; van~der Sloot, A.; Gai{\'n}ski, P.;
  Bengio, Y.; Liu, C.-H.; Tyers, M.; and Batey, R.~A. 2024.
\newblock {RGFN}: Synthesizable molecular generation using {GFlowNets}.
\newblock In \emph{Advances in Neural Information Processing Systems},
  volume~37, 46908--46955.

\bibitem[{Lee et~al.(2025)Lee, Kreis, Veccham, Liu, Reidenbach, Peng, Paliwal,
  Nie, and Vahdat}]{lee2025genmol}
Lee, S.; Kreis, K.; Veccham, S.~P.; Liu, M.; Reidenbach, D.; Peng, Y.; Paliwal,
  S.~G.; Nie, W.; and Vahdat, A. 2025.
\newblock {GenMol}: A drug discovery generalist with discrete diffusion.
\newblock In \emph{International Conference on Machine Learning}, volume 267,
  33205--33226.

\bibitem[{Li et~al.(2025)Li, Song, He et~al.}]{li2025ed2mol}
Li, M.; Song, K.; He, J.; et~al. 2025.
\newblock Electron-density-informed effective and reliable de novo molecular
  design and optimization with {ED2Mol}.
\newblock \emph{Nature Machine Intelligence}, 7: 1355--1368.

\bibitem[{Malkin et~al.(2022)Malkin, Jain, Bengio, Sun, and
  Bengio}]{malkin2022trajectory}
Malkin, N.; Jain, M.; Bengio, E.; Sun, C.; and Bengio, Y. 2022.
\newblock Trajectory balance: Improved credit assignment in {GFlowNets}.
\newblock In \emph{Advances in Neural Information Processing Systems},
  volume~35, 5955--5967.

\bibitem[{Malkin et~al.(2023)Malkin, Lahlou, Deleu, Ji, Hu, Everett, Zhang, and
  Bengio}]{malkin2022gflownets}
Malkin, N.; Lahlou, S.; Deleu, T.; Ji, X.; Hu, E.~J.; Everett, K.~E.; Zhang,
  D.; and Bengio, Y. 2023.
\newblock {GFlowNets} and variational inference.
\newblock In \emph{International Conference on Learning Representations}.

\bibitem[{Morgan(1965)}]{morgan1965generation}
Morgan, H.~L. 1965.
\newblock The generation of a unique machine description for chemical
  structures: A technique developed at {Chemical Abstracts Service}.
\newblock \emph{Journal of Chemical Documentation}, 5(2): 107--113.

\bibitem[{Perez et~al.(2018)Perez, Strub, de~Vries, Dumoulin, and
  Courville}]{perez2018film}
Perez, E.; Strub, F.; de~Vries, H.; Dumoulin, V.; and Courville, A. 2018.
\newblock {FiLM}: Visual reasoning with a general conditioning layer.
\newblock In \emph{AAAI Conference on Artificial Intelligence}, 3942--3951.

\bibitem[{Qu et~al.(2024)Qu, Qiu, Song, Gong, Han, Zheng, Zhou, and
  Ma}]{qu2024molcraft}
Qu, Y.; Qiu, K.; Song, Y.; Gong, J.; Han, J.; Zheng, M.; Zhou, H.; and Ma,
  W.-Y. 2024.
\newblock {MolCRAFT}: Structure-based drug design in continuous parameter
  space.
\newblock In \emph{International Conference on Machine Learning}, volume 235,
  41749--41768.

\bibitem[{{RDKit}(2024)}]{rdkit2024}
{RDKit}. 2024.
\newblock {RDKit}: Open-source cheminformatics.
\newblock \url{https://www.rdkit.org/}.

\bibitem[{Rogers and Hahn(2010)}]{rogers2010extended}
Rogers, D.; and Hahn, M. 2010.
\newblock Extended-connectivity fingerprints.
\newblock \emph{Journal of Chemical Information and Modeling}, 50(5): 742--754.

\bibitem[{Ruiz-Botella, Sales-Pardo, and
  Guimer{\`a}(2026)}]{ruizbotella2026cocograph}
Ruiz-Botella, M.; Sales-Pardo, M.; and Guimer{\`a}, R. 2026.
\newblock A collaborative constrained graph diffusion model for the generation
  of realistic synthetic molecules.
\newblock \emph{Nature Machine Intelligence}, 8: 749--763.

\bibitem[{Schneuing et~al.(2024)Schneuing, Harris, Du, Didi, Jamasb, Igashov,
  Du, Gomes, Blundell, Lio, Welling, Bronstein, and Correia}]{Schneuing2024}
Schneuing, A.; Harris, C.; Du, Y.; Didi, K.; Jamasb, A.; Igashov, I.; Du, W.;
  Gomes, C.; Blundell, T.~L.; Lio, P.; Welling, M.; Bronstein, M.; and Correia,
  B. 2024.
\newblock Structure-based drug design with equivariant diffusion models.
\newblock \emph{Nature Computational Science}, 4(12): 899--909.

\bibitem[{Seo et~al.(2025)Seo, Kim, Shen, Ester, Park, Ahn, and
  Kim}]{seo2025generative}
Seo, S.; Kim, M.; Shen, T.; Ester, M.; Park, J.; Ahn, S.; and Kim, W.~Y. 2025.
\newblock Generative flows on synthetic pathway for drug design.
\newblock In \emph{International Conference on Learning Representations}.

\bibitem[{Seo, Lim, and Kim(2023)}]{seo2023molecular}
Seo, S.; Lim, J.; and Kim, W.~Y. 2023.
\newblock Molecular generative model via retrosynthetically prepared chemical
  building block assembly.
\newblock \emph{Advanced Science}, 10(8): 2206674.

\bibitem[{Shen et~al.(2024)Shen, Seo, Lee, Pandey, Smith, Cherkasov, Kim, and
  Ester}]{shen2024tacogfn}
Shen, T.; Seo, S.; Lee, G.; Pandey, M.; Smith, J.~R.; Cherkasov, A.; Kim,
  W.~Y.; and Ester, M. 2024.
\newblock {TacoGFN}: Target-conditioned {GFlowNet} for structure-based drug
  design.
\newblock \emph{Transactions on Machine Learning Research}, 2024.

\bibitem[{Tran-Nguyen, Jacquemard, and Rognan(2020)}]{tran2020lit}
Tran-Nguyen, V.-K.; Jacquemard, C.; and Rognan, D. 2020.
\newblock {LIT-PCBA}: An unbiased data set for machine learning and virtual
  screening.
\newblock \emph{Journal of Chemical Information and Modeling}, 60(9):
  4263--4273.

\bibitem[{Trott and Olson(2010)}]{trott2010autodock}
Trott, O.; and Olson, A.~J. 2010.
\newblock {AutoDock Vina}: Improving the speed and accuracy of docking with a
  new scoring function, efficient optimization, and multithreading.
\newblock \emph{Journal of Computational Chemistry}, 31(2): 455--461.

\bibitem[{Vinkers et~al.(2003)Vinkers, de~Jonge, Daeyaert, Heeres, Koymans, van
  Lenthe, Lewi, Timmerman, Van~Aken, and Janssen}]{vinkers2003synopsis}
Vinkers, H.~M.; de~Jonge, M.~R.; Daeyaert, F. F.~D.; Heeres, J.; Koymans, L.
  M.~H.; van Lenthe, J.~H.; Lewi, P.~J.; Timmerman, H.; Van~Aken, K.; and
  Janssen, P. A.~J. 2003.
\newblock {SYNOPSIS}: Synthesize and optimize system in silico.
\newblock \emph{Journal of Medicinal Chemistry}, 46(13): 2765--2773.

\bibitem[{Viviano et~al.(2026)Viviano, Younis, Choi, Schmidt, Bengio, and
  Lahlou}]{viviano2026torchgfn}
Viviano, J.~D.; Younis, O.~G.; Choi, S.; Schmidt, V.; Bengio, Y.; and Lahlou,
  S. 2026.
\newblock {torchgfn}: A {PyTorch} {GFlowNet} library.
\newblock arXiv:2305.14594.

\bibitem[{Yu et~al.(2023)Yu, Cai, Wang, Bo, Zhu, and Zheng}]{yu2023uni}
Yu, Y.; Cai, C.; Wang, J.; Bo, Z.; Zhu, Z.; and Zheng, H. 2023.
\newblock {Uni-Dock}: {GPU}-accelerated docking enables ultralarge virtual
  screening.
\newblock \emph{Journal of Chemical Theory and Computation}, 19(11):
  3336--3345.

\bibitem[{Zhou et~al.(2024)Zhou, Rusnac, Park, Canzani, Nguyen, Stewart, Bush,
  Nguyen, Wulff, Yarov-Yarovoy, Zheng, and DiMaio}]{Zhou2024}
Zhou, G.; Rusnac, D.-V.; Park, H.; Canzani, D.; Nguyen, H.~M.; Stewart, L.;
  Bush, M.~F.; Nguyen, P.~T.; Wulff, H.; Yarov-Yarovoy, V.; Zheng, N.; and
  DiMaio, F. 2024.
\newblock An artificial intelligence accelerated virtual screening platform for
  drug discovery.
\newblock \emph{Nature Communications}, 15(1): 7761.

\end{thebibliography}

\clearpage
\raggedbottom
\appendix
\setcounter{equation}{0}
\setcounter{table}{0}
\setcounter{figure}{0}
\renewcommand{\theequation}{S\arabic{equation}}
\renewcommand{\thetable}{S\arabic{table}}
\renewcommand{\thefigure}{S\arabic{figure}}
\section*{Supplementary Material}

\section{Data Preparation and Hierarchical Action Space}
\label{sec:data}

\subsection{Building-block filtering and features}
\label{sec:bb-preparation}

We start from the December 2025 Building Blocks Stock snapshot of the Enamine
Comprehensive Catalog used in our experiments, containing $1{,}664{,}472$
entries before filtering. SMILES are canonicalized and sanitized with
RDKit~\cite{rdkit2024}. We retain a building block (BB) only when it
(i) is RDKit-readable and contains only atoms in
$\{\mathrm{B},\mathrm{C},\mathrm{N},\mathrm{O},\mathrm{F},\mathrm{P},
\mathrm{S},\mathrm{Cl},\mathrm{Br},\mathrm{I}\}$, (ii) matches at least one
reactant-side SMARTS pattern in the reaction set, and (iii) admits successful
feature computation. This procedure retains $1{,}491{,}685$ unique BBs.

Each retained BB is represented by a 1202-dimensional vector composed of a
1024-bit radius-2 Morgan fingerprint~\cite{morgan1965generation}, a 167-bit
MACCS fingerprint~\cite{durant2002reoptimization}, and 11 RDKit-computed
physicochemical descriptors. The descriptors are molecular weight, atom
count, heavy-atom count, hydrogen-bond acceptor and donor counts, aromatic-
and aliphatic-ring counts, LogP, topological polar surface area, rotatable-bond
count, and fraction of sp$^3$ carbon atoms. All 11 descriptor values are
standardized to zero mean and unit variance over the retained library before
being concatenated with the binary fingerprints.

\subsection{Reaction roles and recursive clustering}
\label{sec:roles}

The reaction set contains 71 templates: 58 bimolecular and 13 unimolecular
templates. Reactant queries are reserialized with RDKit, and exactly matching
reactant SMARTS patterns are merged into a common \emph{reaction role}. This
produces 104 unique roles. A BB is assigned to every role whose SMARTS query it
matches; role sets therefore overlap, as described in the main paper. The
template identity and the role matched by the current molecule are retained
when defining a reaction action, so actions associated with different
template--role pairs remain distinct even when they share a role.

Within each role set, we recursively apply bisecting $k$-means with $k=2$ to
the unified BB features. Oversized subsets are recursively divided until every
leaf cluster contains at most 1500
members, satisfying the $K_{\max}=1500$ leaf-action bound defined in the main
paper. This process yields 10,042 role-specific leaf clusters. The
representation of a cluster is the element-wise mean of the
1202-dimensional features of its members.

\subsection{Candidate scoring and masking}
\label{sec:representations}

RDKit PatternFingerprint converts each reactant and product query in a
reaction SMARTS into a 1202-bit vector, matching the width of the BB features.
A bimolecular reaction action concatenates the product fingerprint with the
fingerprint of the complementary reactant role; a unimolecular action
concatenates its reactant and product fingerprints. Both reaction-action
representations are therefore 2404-dimensional. Cluster and individual-BB
candidates use 1202-dimensional centroid and BB representations,
respectively. Type-specific encoders map these representations to
256-dimensional keys, while the molecular Graph Transformer produces the
initial 256-dimensional query $q^{(1)}$.

For the query $q^{(j)}$ at decision level $j$ and candidate key $k_i$ at
that level, reaction, cluster, unimolecular, and BB logits use the scaled dot
product
\begin{equation}
u_i=\frac{(q^{(j)})^\top k_i}{\sqrt{256}}.
\label{eq:candidate-score}
\end{equation}
Termination is scored by a separate MLP applied to the molecular query.
For FiLM conditioning between levels, let $h$ be the selected reaction
representation before cluster selection or the selected cluster
representation before BB selection. The query is updated by
\begin{equation}
q^{(j+1)}
=\alpha_{\mathrm{FiLM}}(h)\odot q^{(j)}+\delta_{\mathrm{FiLM}}(h).
\end{equation}
Unimolecular reactions and termination compete with BB choices in the same
leaf-level softmax.

Every softmax is normalized only over valid candidates. Reaction masks enforce
template applicability and the maximum reaction depth. A selected bimolecular
action restricts clusters to its complementary role, and the selected cluster
restricts the BB candidates. Termination is masked until at least one reaction
has been executed.

At the source, the selection of a role-specific cluster and a BB defines a
labelled initial action. Selecting the same BB through different roles
defines distinct actions, both at initialization and when selecting a BB as
a later reactant. The initial role is retained as context for the first
reaction and determines its candidate reactant roles. When a later leaf
decision selects a BB, the model simulates the chosen reaction. Its product
becomes the current molecule for the next stage, whose candidates are
determined from that product. The selected BB's role applies to the current
reaction only.

A complete forward trajectory records its labelled initial action and
subsequent macro-actions, including its termination decision. If a
unimolecular reaction or termination is chosen after a bimolecular reaction
and cluster have been selected, the selected prefix remains part of the
macro-action label. Such labels distinguish forward paths even when they
produce the same molecular outcome. Only executed chemical reactions
contribute to the reaction count $\ell(\tau)$.

SCENT uses a cost-guided backward policy and a dynamic building-block
library that can reuse high-reward intermediates~\cite{gainski2025scalable}.
HRFlowNet uses a reaction-role hierarchy to select building blocks from the
preprocessed library and applies a reaction-depth discount to favor shorter
generation routes.

\section{Labelled Trajectories and the Full-Path Backward Factor}
\label{sec:backward}

\subsection{Reverse-route enumeration and backward factor}

For a terminal molecule $m$, reverse applications of the reaction templates
enumerate complete decompositions into the preprocessed BB stock within the
same maximum route depth as forward generation. In a bimolecular reverse
step, at least one recovered reactant must belong to the stock. If only one
reactant is in stock, the search can continue from the other reactant.
Unimolecular reverse steps can also be followed recursively. Stock
membership is determined by canonical SMILES.

Let $\mathcal{E}_{\mathrm{rev}}(m)$ denote the complete route records
returned by this enumeration. Let $\mathcal{L}_{\mathrm{rev}}(m)$ be the set
of enumerated reaction counts and $c_{\ell}^{\mathrm{rev}}(m)$ the number of
records with $\ell$ reactions. The total reverse-route count is

\begin{equation}
N_{\mathrm{rev}}(m)
=|\mathcal{E}_{\mathrm{rev}}(m)|
=\sum_{\ell\in\mathcal{L}_{\mathrm{rev}}(m)}c_{\ell}^{\mathrm{rev}}(m).
\label{eq:route-count}
\end{equation}

In the original HRFlowNet experiments, the term used in the TB denominator
for a complete forward trajectory ending at $m$ is the fixed full-path
factor $1/N_{\mathrm{rev}}(m)$ when $N_{\mathrm{rev}}(m)>0$. It contributes
$-\log N_{\mathrm{rev}}(m)$ once per trajectory in log space. The
reverse-route count approximates the multiplicity of labelled forward paths.
The reverse-route count is based on the complete decompositions returned by
reverse enumeration. Forward paths are distinguished by their sequences of
labelled actions.

\subsection{Molecule-level target weighting}

Fix $(\mathbf{w},\beta)$ and let $\mathcal{F}(m)$ be the set of complete
labelled forward trajectories ending at molecule $m$. The probability
$P_F(\tau\mid\mathbf{w},\beta)$ is the product of the selected macro-action
probabilities, including initialization and termination. The molecule-level
probability sums these probabilities:

\begin{equation}
P_F(m\mid\mathbf{w},\beta)
=\sum_{\tau\in\mathcal{F}(m)}P_F(\tau\mid\mathbf{w},\beta).
\end{equation}

For $N_{\mathrm{rev}}(m)>0$, suppose the TB relation holds for every
trajectory in $\mathcal{F}(m)$ at the fixed condition. With the full-path
backward factor, trajectory balance gives

\begin{equation}
Z(\mathbf{w},\beta)P_F(\tau\mid\mathbf{w},\beta)
=\frac{\widetilde R(\tau\mid\mathbf{w},\beta)}{N_{\mathrm{rev}}(m)}.
\end{equation}

The same $Z(\mathbf{w},\beta)$ applies to all trajectories at this
condition. Summing over $\mathcal{F}(m)$ gives the molecule-level target
relation

\begin{equation}
Z(\mathbf{w},\beta)P_F(m\mid\mathbf{w},\beta)
=\frac{\displaystyle\sum_{\tau\in\mathcal{F}(m)}
    \widetilde R(\tau\mid\mathbf{w},\beta)}{N_{\mathrm{rev}}(m)}.
\label{eq:molecule-aggregation}
\end{equation}

The inverse reverse-route count is constant across forward trajectories to
the same molecule. The sum retains the TB reward for each distinct labelled
trajectory. Equation~\eqref{eq:molecule-aggregation} describes the target
under exact TB for the fixed condition. Empirical sampling frequencies
depend on how closely the learned policy satisfies this relation.

\section{Model and Training Details}
\label{sec:implementation}

\subsection{Network configuration}

The molecular query tower is a four-layer Graph Transformer with a
256-dimensional hidden representation and four attention heads. Atom and
bond inputs use standard categorical molecular-graph features. Candidate
MLPs produce 256-dimensional keys. Selected reaction-action and cluster
representations condition the next decision level through FiLM
\cite{perez2018film}.

Table~\ref{tab:training-config} summarizes the remaining training
configuration. Unless explicitly varied in the reaction-depth study, the
same configuration is used for all five targets.

\begin{table}[t]
\centering
\footnotesize
\caption{HRFlowNet model and training configuration for the experiments reported in the main text.}
\label{tab:training-config}
\begin{tabular}{@{}p{0.48\columnwidth}p{0.46\columnwidth}@{}}
\toprule
Setting & Value \\
\midrule
Graph Transformer & 4 layers; hidden size 256; 4 heads \\
Candidate-key dimension & 256 \\
Training iterations & 1000 \\
Batch size & 64 trajectories \\
Default reaction-count range & 1--3 \\
Adam learning rates & Policy: $10^{-4}$; $\log Z$: $10^{-3}$ \\
Preference distribution & Dirichlet$(0.5,0.5)$ \\
Reward inverse temperature $\beta$ & Uniform$[16,64]$ \\
Default $\gamma_{\mathrm{step}}$ & 0.6 \\
Full-path backward factor & $1/N_{\mathrm{rev}}(m)$ for $N_{\mathrm{rev}}(m)>0$
  (Section~\ref{sec:backward}) \\
Failed/nonnegative docking log-reward & $-100$ \\
Runs & 4 \\
\bottomrule
\end{tabular}
\end{table}

\subsection{Conditional reward}
\label{sec:conditional-reward}

For a trajectory $\tau$ terminating at molecule $m(\tau)$ after
$\ell(\tau)$ reactions, the two-dimensional discounted reward vector is
\begin{equation}
\mathbf r_\gamma(\tau)
=\gamma_{\mathrm{step}}^{\ell(\tau)}
\left[
\operatorname{QED}(m(\tau)),
-0.1V_{\mathrm{vina}}(m(\tau))
\right].
\end{equation}
The policy and the learned log-normalizer are conditioned on
$(\mathbf{w},\beta)$. We write the log-normalizer as
$\log Z(\mathbf{w},\beta)$. During training, each trajectory draws
$\mathbf{w}=(w_{\mathrm{qed}},w_{\mathrm{vina}})$ independently from
$\operatorname{Dirichlet}(0.5,0.5)$. The same uniform distribution over
$[16,64]$ is used to sample $\beta$ for all targets and discount settings.

For a successful docking result with $V_{\mathrm{vina}}(m(\tau))<0$, define
the scalar route reward as
$R_\gamma(\tau\mid\mathbf{w})=\mathbf{w}^{\top}\mathbf r_\gamma(\tau)$. The
reward entering TB is

\begin{equation}
\widetilde R(\tau\mid\mathbf{w},\beta)
=R_\gamma(\tau\mid\mathbf{w})^\beta.
\end{equation}

Invalid conformers, docking failures, and nonnegative parsed Vina scores
receive a final TB log-reward $\log\widetilde R_{\mathrm{fail}}=-100$, so
$\widetilde R_{\mathrm{fail}}=\exp(-100)$. This assignment is made directly
in the final log-reward space.

\subsection{Training procedure}

At each training iteration, the conditional hierarchical policy samples a
batch of complete macro-action trajectories and records their forward
log-probabilities. QED and Uni-Dock scores determine the terminal property
components. The reaction-count discount, inverse temperature, and failure
assignment give the final TB log-reward for each trajectory. With the
trajectory's full-path backward factor, its forward log-probability and
final log-reward enter the same TB loss. An Adam update jointly optimizes
the hierarchical policy, including the shared Graph Transformer, and the
conditional log-normalizer $\log Z(\mathbf{w},\beta)$.

\section{Experimental Protocol}
\label{sec:protocol}

\subsection{Uni-Dock scoring}
\label{sec:docking}

\begin{table}[t]
\centering
\small
\caption{Docking-box centers derived from the reference ligands. Coordinates
are in \AA.}
\label{tab:docking-centers}
\begin{tabular}{@{}lrrr@{}}
\toprule
Target & $x$ & $y$ & $z$ \\
\midrule
ALDH1       &  34.43 & -16.88 &  13.77 \\
ADRB2       &  -1.96 & -12.27 & -48.98 \\
ESR\_ago    & -35.22 &   4.64 &  20.78 \\
ESR\_antago &  17.85 &  35.51 &  52.49 \\
FEN1        & -17.19 &  -5.05 &   0.62 \\
\bottomrule
\end{tabular}
\end{table}

\begin{table*}[!t]
\centering
\small
\caption{Generation settings for the original comparison reported in the main text. ``Full'' denotes the
$1{,}491{,}685$-BB preprocessed library.}
\label{tab:baseline-settings}
\begin{tabular*}{\textwidth}{@{\extracolsep{\fill}}lllll@{}}
\toprule
Method & Generation space & Reaction templates & BB set & Reaction count \\
\midrule
FragGFN & Fragment based & --- & Native fragments & Model specific \\
FragGFN+SA & Fragment based & --- & Native fragments & Model specific \\
SynFlowNet & Reaction driven & 105 (native configuration) & Shared 7000 subset & 1--4 \\
RGFN & Reaction driven & 71 & Shared 7000 subset & 1--4 \\
RxnFlow & Reaction driven & Official configuration & Full & 1--3 \\
HRFlowNet & Hierarchical reaction driven & 71 & Full & 1--3 \\
\bottomrule
\end{tabular*}
\end{table*}

We use five targets from LIT-PCBA~\cite{tran2020lit}. For every generated
SMILES, RDKit first generates a three-dimensional conformer with
srETKDGv3 and random seed 1. Uni-Dock Tools then runs the
\texttt{unidock\_pipeline} with the Vina scoring function
\cite{yu2023uni,trott2010autodock}, one output pose, seed 1, and
\texttt{search\_mode=balance}. The docking box center is the mean coordinate
of the atoms in the corresponding LIT-PCBA reference ligand. The pipeline
default box extent used in the experiments is $22.5$~\AA{} along each axis.
The centers are listed in Table~\ref{tab:docking-centers}. Invalid
conformers, failed docking jobs, and nonnegative parsed scores are flagged
as unsuccessful. During training they receive the failure reward specified
in Section~\ref{sec:conditional-reward}. Unsuccessful attempts are excluded
from downstream molecular selection.

\subsection{Candidate generation and common selection}

For each method, target, and run in the main comparison, we request
$64{,}000$ generation attempts. Invalid conformers, docking failures, and
nonnegative-score attempts count toward this requested-attempt budget but do
not enter the successful-molecule set. The common postprocessing pipeline
retains unique, RDKit-valid molecules with successful Uni-Dock scores and
$\operatorname{QED}>0.5$, then greedily constructs a Vina-ranked set while enforcing
a minimum Morgan--Tanimoto distance greater than 0.5 from the selected set.
Unless stated
otherwise, evaluation uses the resulting top 100 molecules. The budget is
defined on requested attempts rather than successful molecules.
For library scaling, Vina, QED, and planning success use the selected top
100. Unique valid yield and diversity statistics use the late-training pool
from the final 400 training iterations.

The unweighted property score used for the reward curves and
reaction-depth sensitivity analysis is
\begin{equation}
S_{\mathrm{prop}}(m)
=\operatorname{QED}(m)-0.1V_{\mathrm{vina}}(m).
\end{equation}
This diagnostic score is evaluated before applying preference weights,
reaction-depth discounting, or inverse-temperature scaling.

\subsection{Baseline alignment}

All methods use QED and $-0.1V_{\mathrm{vina}}$ as target-property components
and share the downstream evaluation protocol. RxnFlow uses its official
implementation with the complete preprocessed BB library. SynFlowNet and RGFN
use the same randomly selected 7000-BB subset, with 105 and 71 reaction
templates, respectively. The fragment-based baselines retain their original
generation spaces. Table~\ref{tab:baseline-settings} summarizes the resulting
comparison settings.

\subsection{AiZynthFinder evaluation}
\label{sec:aizynth}

Retrosynthetic planning uses AiZynthFinder
v4.4.1~\cite{genheden2020aizynthfinder} with the \texttt{uspto} expansion
and filter policies. All methods share a custom stock constructed from the
complete preprocessed library of 1,491,685 building blocks. The remaining
search settings use the defaults in v4.4.1. Planning success is the fraction
of evaluated molecules for which \texttt{is\_solved} is true, indicating
that the search found a complete route to the predefined stock. We read
\texttt{number\_of\_steps} for solved molecules only. For the main
comparison, we average the step counts within each run over solved molecules
and report the mean and standard deviation of those run means across runs
containing at least one solved molecule. Forward generation depth counts the
chemical reactions executed during molecule construction.

The main comparison and the building-block library scaling study evaluate
planning on the diversity-constrained, Vina-ranked top 100 for each run. The
discount-sensitivity study evaluates planning on 100 unique molecules
randomly sampled from the successfully scored pool in iterations 600--999
for each target, discount, and run. The next subsection describes the
planning samples collected at exact forward reaction counts.

\subsection{Fixed reaction-count evaluation}
\label{sec:fixed-reaction-count}

We evaluated molecules generated by carrying out exactly one, two, three, or
four chemical reactions. The target-independent random policy contributed
400 unique molecules at each reaction count. The random policy starts from a
randomly selected building block and, at each subsequent step, samples an
applicable reaction template and any required compatible co-reactant.

For target-guided HRFlowNet, each of four runs per target and reaction count
contributed 100 unique molecules sampled from the final 400 training
iterations. This sample was collected without docking-based top-$k$
selection. We report the fraction of molecules solved by AiZynthFinder. For
each target and reaction count, Table~\ref{tab:step_analysis} of the main text summarizes the
mean and standard deviation of the four run-level success percentages.

\section{Extended Results for the Original Experiments}
\label{sec:extended-results}

\subsection{Building-block-library scaling}
\label{sec:bb-scaling-supp}

We evaluate the effect of the available BB-library size on ADRB2 using
libraries of 7K, 50K, 200K, 750K, and 1.49M BBs. Each setting uses four
runs and the same training and postprocessing protocol. For each
reduced size, the same randomly sampled BB subset is shared across the four
runs, and the role-specific hierarchy is rebuilt for that subset. Vina and QED
are computed on the diversity-constrained top-100 molecules. Unique valid
yield (UVY) is the number of distinct RDKit-valid molecules first discovered
and successfully scored by Uni-Dock during the final 400 training iterations, divided by
$25{,}600$ generation attempts. Internal diversity, defined as one minus the
mean pairwise Morgan--Tanimoto similarity, and Bemis--Murcko scaffold diversity
are computed on five random 1,000-molecule subsamples from the same late-stage
pool within each run. Planning success is evaluated on the same
diversity-constrained top-100 sets as Vina and QED.
Tables~\ref{tab:bb-scaling-performance} and
\ref{tab:bb-scaling-diversity} extend the compact scaling table in the main
paper with QED, scaffold statistics, and planning success.

\begin{table}[!t]
\centering
\scriptsize
\setlength{\tabcolsep}{2.4pt}
\caption{ADRB2 property, yield, and planning results across BB-library sizes.
Values are mean $\pm$ standard deviation over four runs. Vina, QED, and
planning success (Plan.) use the diversity-constrained top 100; UVY uses the
late-stage pool.}
\label{tab:bb-scaling-performance}
\begin{tabular*}{\columnwidth}{@{\extracolsep{\fill}}lcccc@{}}
\toprule
BB library & Vina $\downarrow$ & QED $\uparrow$ &
UVY (\%) $\uparrow$ & Plan.\ (\%) $\uparrow$ \\
\midrule
7K    & $-11.795{\pm}.026$ & $.698{\pm}.010$ & $29.69{\pm}4.19$ & $68.50{\pm}19.82$ \\
50K   & $-12.268{\pm}.061$ & $.696{\pm}.006$ & $76.59{\pm}4.41$ & $16.75{\pm}5.06$ \\
200K  & $-12.318{\pm}.145$ & $.680{\pm}.010$ & $97.95{\pm}.70$  & $23.75{\pm}9.95$ \\
750K  & $-12.310{\pm}.131$ & $.693{\pm}.022$ & $98.91{\pm}.33$  & $25.75{\pm}14.22$ \\
1.49M & $-12.128{\pm}.053$ & $.703{\pm}.012$ & $98.55{\pm}.41$  & $57.50{\pm}12.04$ \\
\bottomrule
\end{tabular*}
\end{table}

\begin{table}[!t]
\centering
\footnotesize
\setlength{\tabcolsep}{4pt}
\caption{ADRB2 molecular and scaffold diversity across BB-library sizes.
IntDiv, unique scaffold count ($N_{\mathrm{scaf}}$), and scaffold diversity
(ScafDiv) use five late-stage subsamples per run. Values are mean
$\pm$ standard deviation over four runs.}
\label{tab:bb-scaling-diversity}
\begin{tabular*}{\columnwidth}{@{\extracolsep{\fill}}lccc@{}}
\toprule
BB library & IntDiv $\uparrow$ &
$N_{\mathrm{scaf}}$ $\uparrow$ & ScafDiv $\uparrow$ \\
\midrule
7K    & $.854{\pm}.005$ & $968.8{\pm}4.9$  & $.969{\pm}.005$ \\
50K   & $.858{\pm}.005$ & $984.0{\pm}2.5$  & $.984{\pm}.003$ \\
200K  & $.865{\pm}.006$ & $977.9{\pm}7.2$  & $.978{\pm}.007$ \\
750K  & $.867{\pm}.003$ & $975.6{\pm}18.8$ & $.976{\pm}.019$ \\
1.49M & $.862{\pm}.004$ & $962.8{\pm}7.2$  & $.963{\pm}.007$ \\
\bottomrule
\end{tabular*}
\end{table}

Increasing the library from 7K to 200K sharply improves both docking and UVY.
Beyond 200K, UVY largely saturates while molecular and scaffold diversity
remain high, and the best mean Vina score occurs at 200K rather than 1.49M.
Performance therefore does not improve monotonically under a finite training
budget. Planning success is likewise non-monotonic, showing that a larger
available BB library alone does not guarantee easier retrosynthetic recovery
among docking-ranked candidates.

\begin{table*}[!t]
\centering
\footnotesize
\setlength{\tabcolsep}{2.5pt}
\caption{Target-wise sensitivity to the reaction-depth discount. Property
score and planning success are higher-is-better; generation depth is the
number of forward reactions executed by HRFlowNet. Bold marks the best mean
property score and planning success within each target.}
\label{tab:gamma-full}
\begin{tabular*}{\textwidth}{@{\extracolsep{\fill}}llccccc@{}}
\toprule
Metric & Target & $\gamma_{\mathrm{step}}=1.0$ & $\gamma_{\mathrm{step}}=0.8$ & $\gamma_{\mathrm{step}}=0.7$ &
$\gamma_{\mathrm{step}}=0.6$ & $\gamma_{\mathrm{step}}=0.5$ \\
\midrule
\multirow{5}{*}{$S_{\mathrm{prop}}$}
& ADRB2       & $1.512{\pm}.012$ & $1.605{\pm}.045$ & $\mathbf{1.611{\pm}.024}$ & $1.602{\pm}.027$ & $\mathbf{1.611{\pm}.041}$ \\
& ALDH1       & $1.370{\pm}.014$ & $1.485{\pm}.013$ & $\mathbf{1.540{\pm}.029}$ & $1.533{\pm}.020$ & $1.538{\pm}.022$ \\
& ESR\_ago    & $1.440{\pm}.002$ & $1.549{\pm}.018$ & $1.584{\pm}.048$ & $1.615{\pm}.006$ & $\mathbf{1.623{\pm}.026}$ \\
& ESR\_antago & $1.345{\pm}.041$ & $1.504{\pm}.048$ & $1.585{\pm}.010$ & $\mathbf{1.598{\pm}.016}$ & $1.519{\pm}.025$ \\
& FEN1        & $1.134{\pm}.022$ & $1.232{\pm}.047$ & $1.302{\pm}.017$ & $\mathbf{1.327{\pm}.035}$ & $1.289{\pm}.024$ \\
\midrule
\multirow{5}{*}{Gen.\ depth}
& ADRB2       & $2.60{\pm}.02$ & $1.20{\pm}.04$ & $1.06{\pm}.01$ & $1.04{\pm}.00$ & $1.03{\pm}.01$ \\
& ALDH1       & $2.77{\pm}.03$ & $1.62{\pm}.02$ & $1.23{\pm}.02$ & $1.08{\pm}.02$ & $1.05{\pm}.01$ \\
& ESR\_ago    & $2.66{\pm}.01$ & $1.36{\pm}.05$ & $1.12{\pm}.04$ & $1.05{\pm}.01$ & $1.04{\pm}.00$ \\
& ESR\_antago & $2.79{\pm}.08$ & $1.49{\pm}.11$ & $1.18{\pm}.01$ & $1.08{\pm}.01$ & $1.04{\pm}.00$ \\
& FEN1        & $2.78{\pm}.08$ & $1.58{\pm}.12$ & $1.23{\pm}.03$ & $1.07{\pm}.01$ & $1.04{\pm}.00$ \\
\midrule
\multirow{5}{*}{Plan success (\%)}
& ADRB2       & $23.5{\pm}3.3$ & $43.2{\pm}14.4$ & $60.0{\pm}13.4$ & $\mathbf{66.5{\pm}1.7}$ & $53.8{\pm}18.0$ \\
& ALDH1       & $21.0{\pm}7.0$ & $53.8{\pm}10.7$ & $61.2{\pm}6.3$ & $62.2{\pm}3.3$ & $\mathbf{67.2{\pm}1.0}$ \\
& ESR\_ago    & $21.8{\pm}5.4$ & $64.8{\pm}5.2$ & $71.8{\pm}7.3$ & $74.0{\pm}8.7$ & $\mathbf{76.2{\pm}14.2}$ \\
& ESR\_antago & $18.2{\pm}9.8$ & $55.5{\pm}9.0$ & $71.5{\pm}2.4$ & $\mathbf{76.2{\pm}2.9}$ & $70.8{\pm}6.4$ \\
& FEN1        & $23.8{\pm}2.6$ & $49.2{\pm}3.9$ & $61.2{\pm}4.4$ & $\mathbf{73.8{\pm}8.9}$ & $71.2{\pm}2.6$ \\
\bottomrule
\end{tabular*}
\end{table*}

\begin{table*}[!t]
\centering
\footnotesize
\setlength{\tabcolsep}{2.5pt}
\caption{Target-wise molecular and scaffold diversity in the
reaction-depth-discount study. IntDiv denotes Morgan-fingerprint internal
diversity and ScafDiv denotes the fraction of unique Bemis--Murcko scaffolds
in the late-stage subsamples. Values are mean $\pm$ standard
deviation over four runs.}
\label{tab:gamma-diversity}
\begin{tabular*}{\textwidth}{@{\extracolsep{\fill}}llccccc@{}}
\toprule
Metric & Target & $\gamma_{\mathrm{step}}=1.0$ & $\gamma_{\mathrm{step}}=0.8$ & $\gamma_{\mathrm{step}}=0.7$ &
$\gamma_{\mathrm{step}}=0.6$ & $\gamma_{\mathrm{step}}=0.5$ \\
\midrule
\multirow{5}{*}{IntDiv}
& ADRB2       & $.857{\pm}.005$ & $.865{\pm}.003$ & $.864{\pm}.005$ & $.862{\pm}.004$ & $.865{\pm}.004$ \\
& ALDH1       & $.864{\pm}.002$ & $.862{\pm}.004$ & $.856{\pm}.005$ & $.857{\pm}.004$ & $.856{\pm}.001$ \\
& ESR\_ago    & $.857{\pm}.002$ & $.856{\pm}.004$ & $.851{\pm}.008$ & $.855{\pm}.004$ & $.851{\pm}.007$ \\
& ESR\_antago & $.864{\pm}.002$ & $.857{\pm}.003$ & $.852{\pm}.003$ & $.853{\pm}.003$ & $.859{\pm}.003$ \\
& FEN1        & $.861{\pm}.003$ & $.860{\pm}.003$ & $.859{\pm}.002$ & $.858{\pm}.004$ & $.857{\pm}.003$ \\
\midrule
\multirow{5}{*}{ScafDiv}
& ADRB2       & $.890{\pm}.016$ & $.977{\pm}.015$ & $.973{\pm}.015$ & $.963{\pm}.007$ & $.977{\pm}.015$ \\
& ALDH1       & $.992{\pm}.006$ & $.998{\pm}.001$ & $.997{\pm}.001$ & $.994{\pm}.002$ & $.996{\pm}.002$ \\
& ESR\_ago    & $.962{\pm}.005$ & $.990{\pm}.001$ & $.991{\pm}.004$ & $.991{\pm}.003$ & $.990{\pm}.002$ \\
& ESR\_antago & $.991{\pm}.006$ & $.995{\pm}.003$ & $.994{\pm}.001$ & $.993{\pm}.003$ & $.993{\pm}.002$ \\
& FEN1        & $.998{\pm}.002$ & $.999{\pm}.001$ & $.995{\pm}.005$ & $.996{\pm}.003$ & $.994{\pm}.003$ \\
\bottomrule
\end{tabular*}
\end{table*}

\subsection{Target-wise reaction-depth discount sensitivity}
\label{sec:gamma-results}

\paragraph{Evaluation protocol.}

We train HRFlowNet with
$\gamma_{\mathrm{step}}\in\{1.0,0.8,0.7,0.6,0.5\}$ independently for each
target. The common property score and generation depth are computed over the
unique, successfully scored molecules generated during iterations 600--999 in
every run. Internal and scaffold diversity follow the five-subsample protocol
used in the scaling study. Planning success uses the random 100-molecule sample
described in Section~\ref{sec:aizynth}.
Tables~\ref{tab:gamma-full} and \ref{tab:gamma-diversity} report mean and
standard deviation over four runs for every target. These target-wise values
underlie the macro averages reported in the main paper.

Across targets, setting $\gamma_{\mathrm{step}}<1$ sharply reduces
generation depth and improves planning success. The best target-wise value
varies, but $\gamma_{\mathrm{step}}=0.6$ provides the strongest macro-level
balance: it attains the best macro-averaged property score and planning
success reported in the main paper, whereas the stronger discount at 0.5
provides only a small additional reduction in mean depth. 

The target-wise
standard deviations also show why selecting the default from a single target
would be unreliable.
Within each target, the difference between the highest and lowest mean
IntDiv across the five discounts is at most 0.012. The mean ScafDiv across
discounted settings ranges from 0.963 to 0.999. The reductions in route depth and improvements in planning success
are not accompanied by an observed collapse in molecular or scaffold diversity.

\begin{figure*}[!t]
\centering
\includegraphics[width=0.47\textwidth]{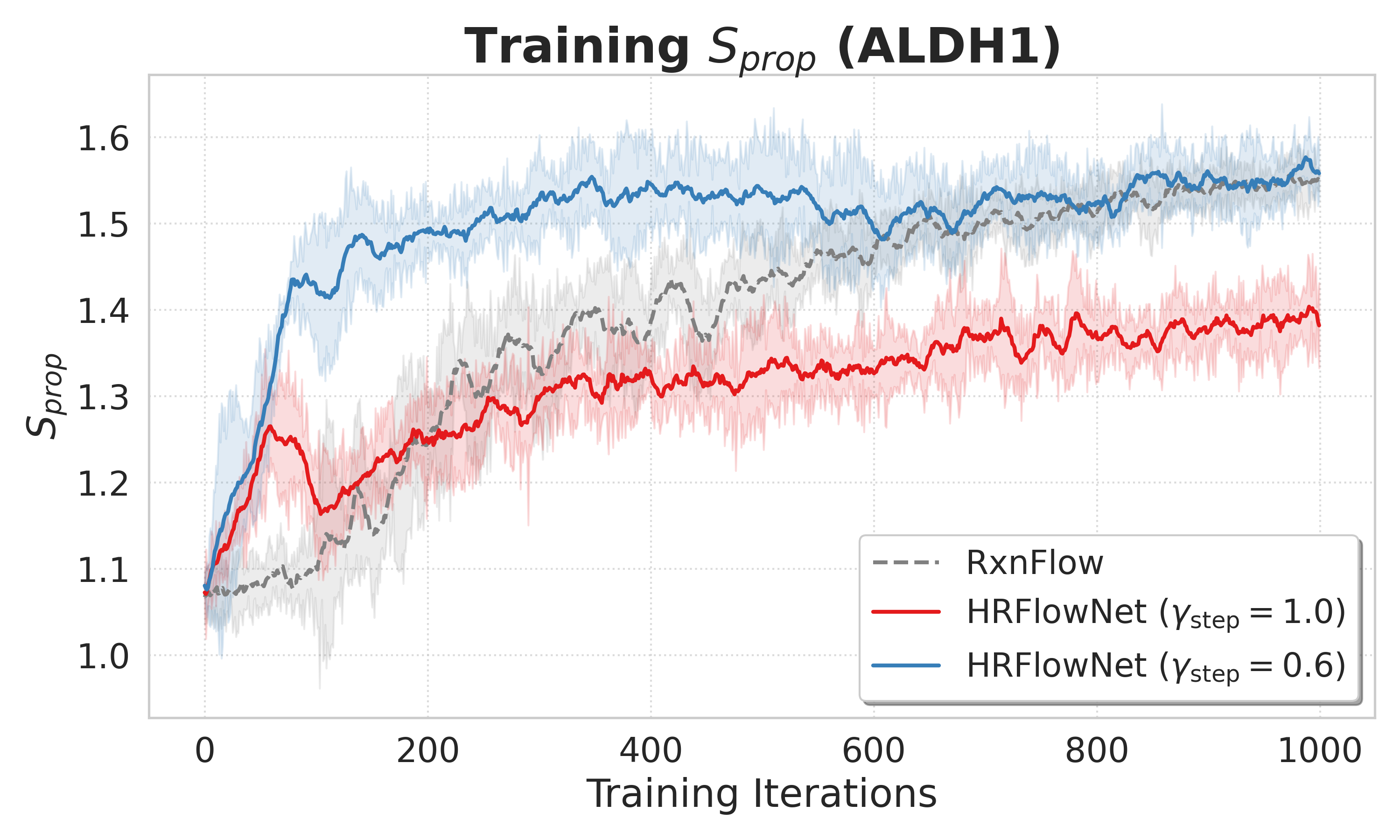}\hfill
\includegraphics[width=0.47\textwidth]{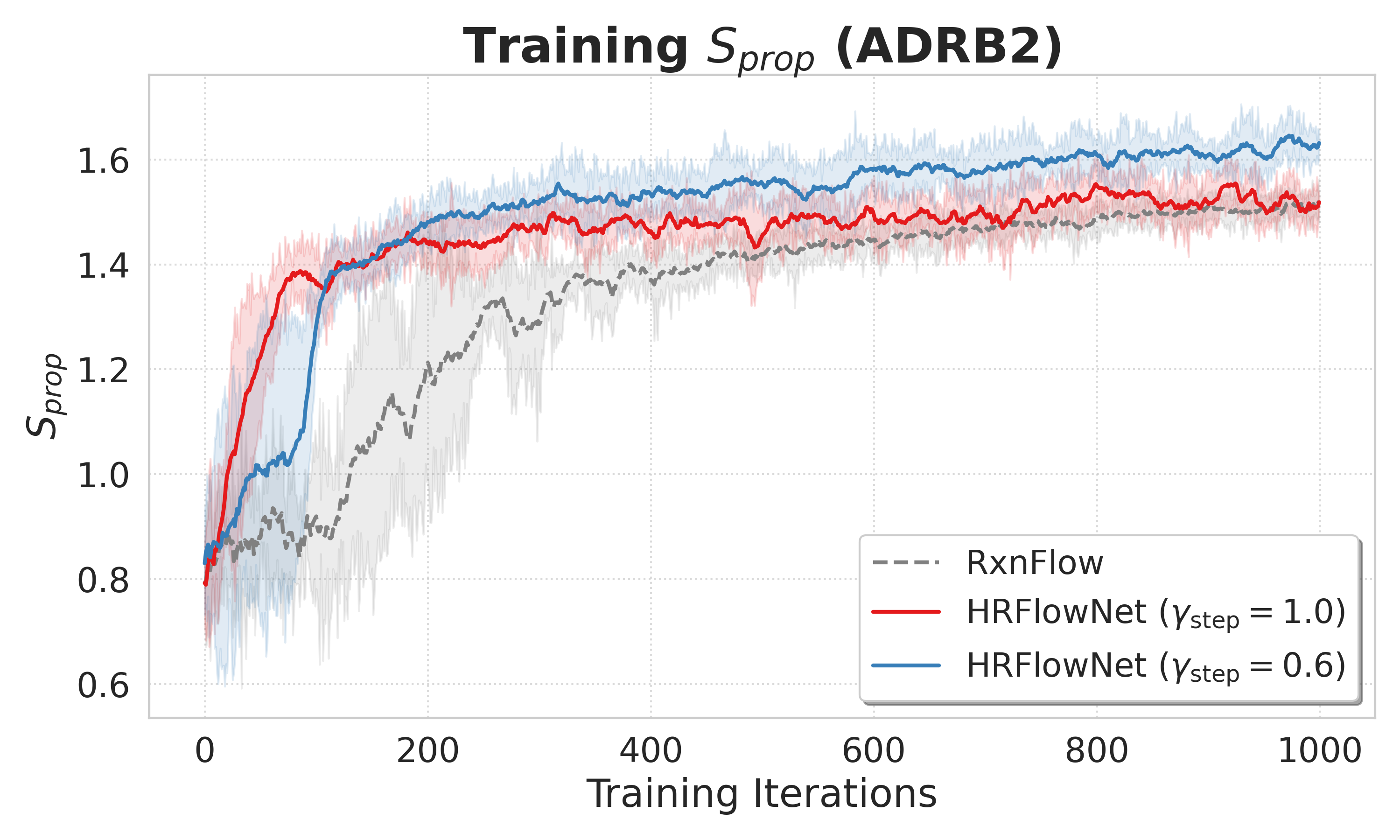}\\[3pt]
\includegraphics[width=0.47\textwidth]{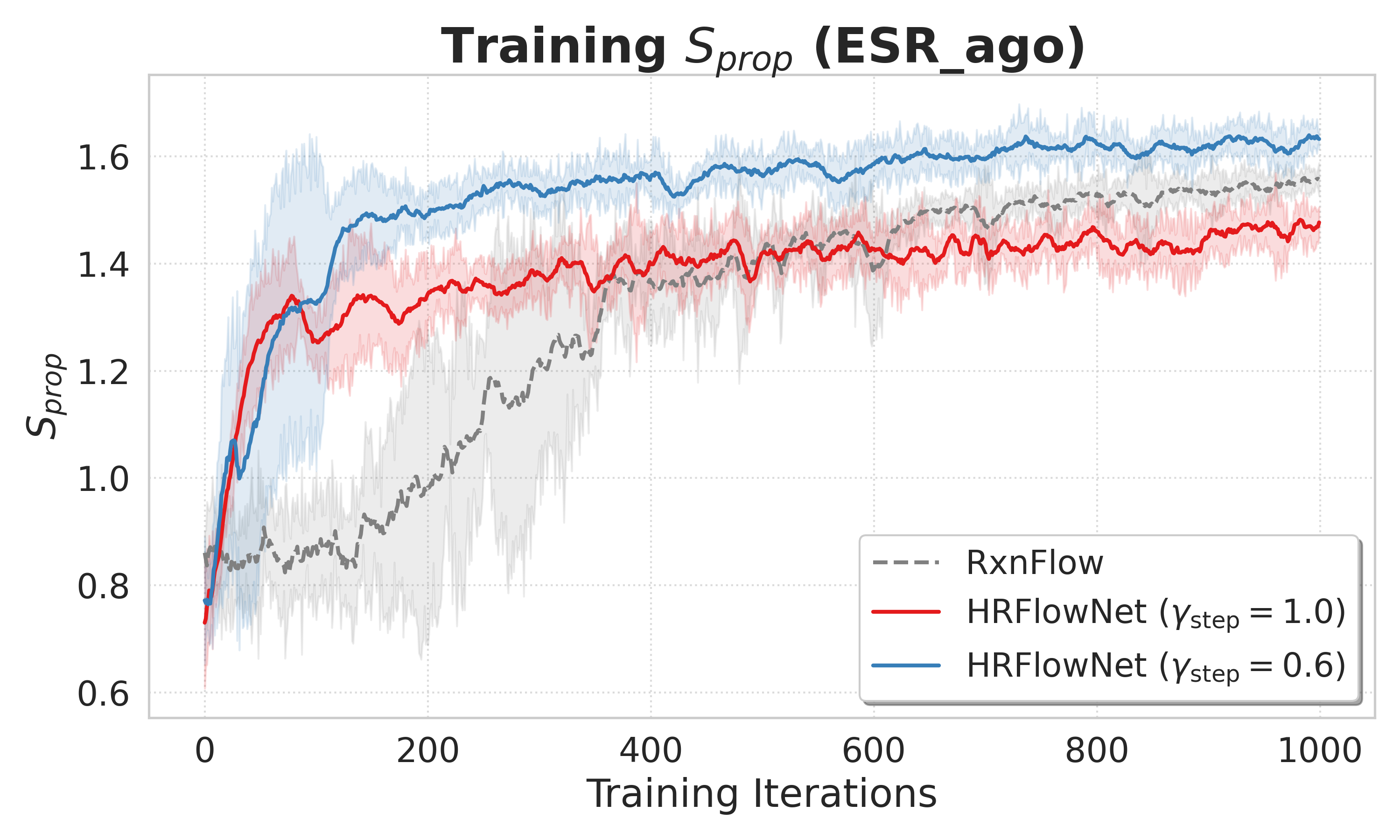}\hfill
\includegraphics[width=0.47\textwidth]{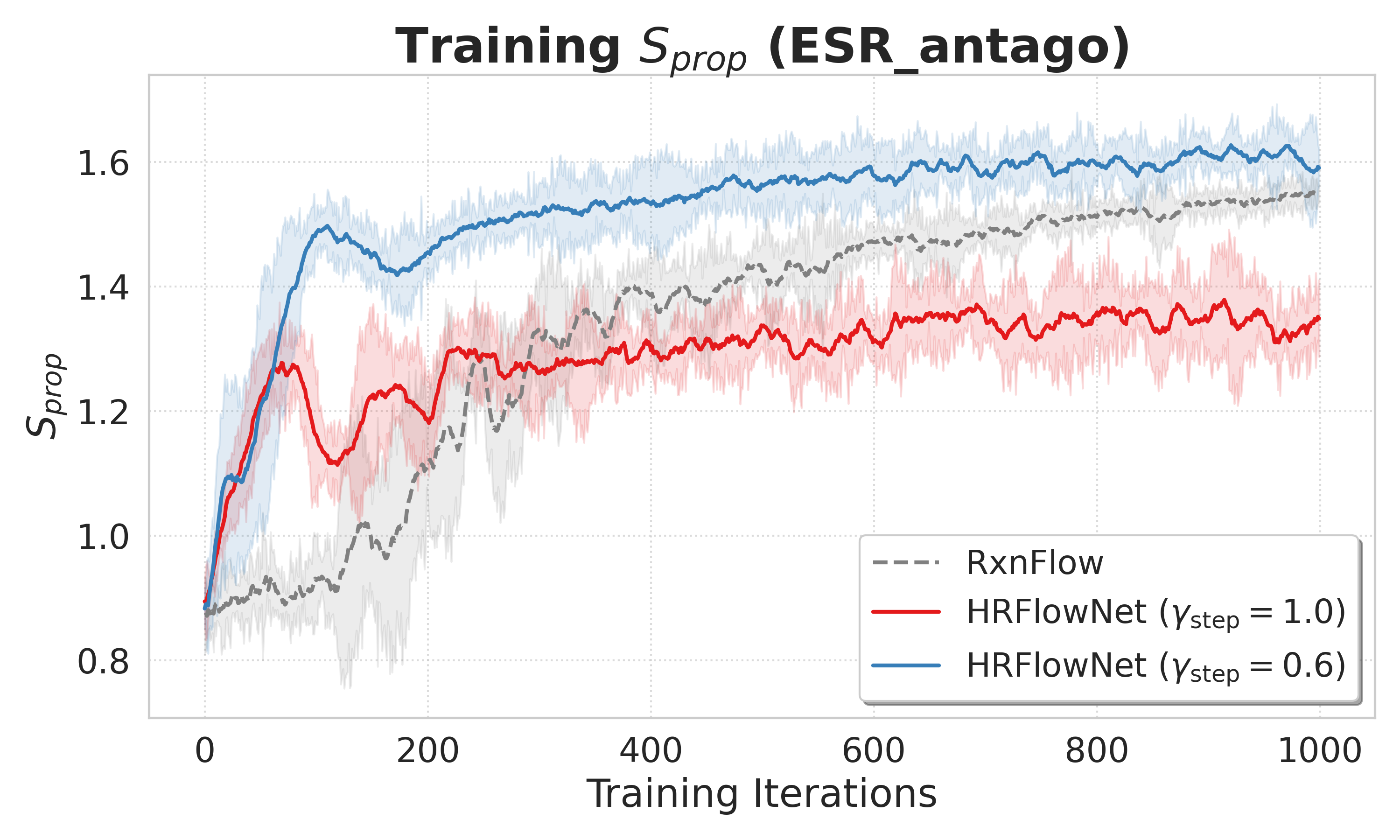}\\[3pt]
\includegraphics[width=0.47\textwidth]{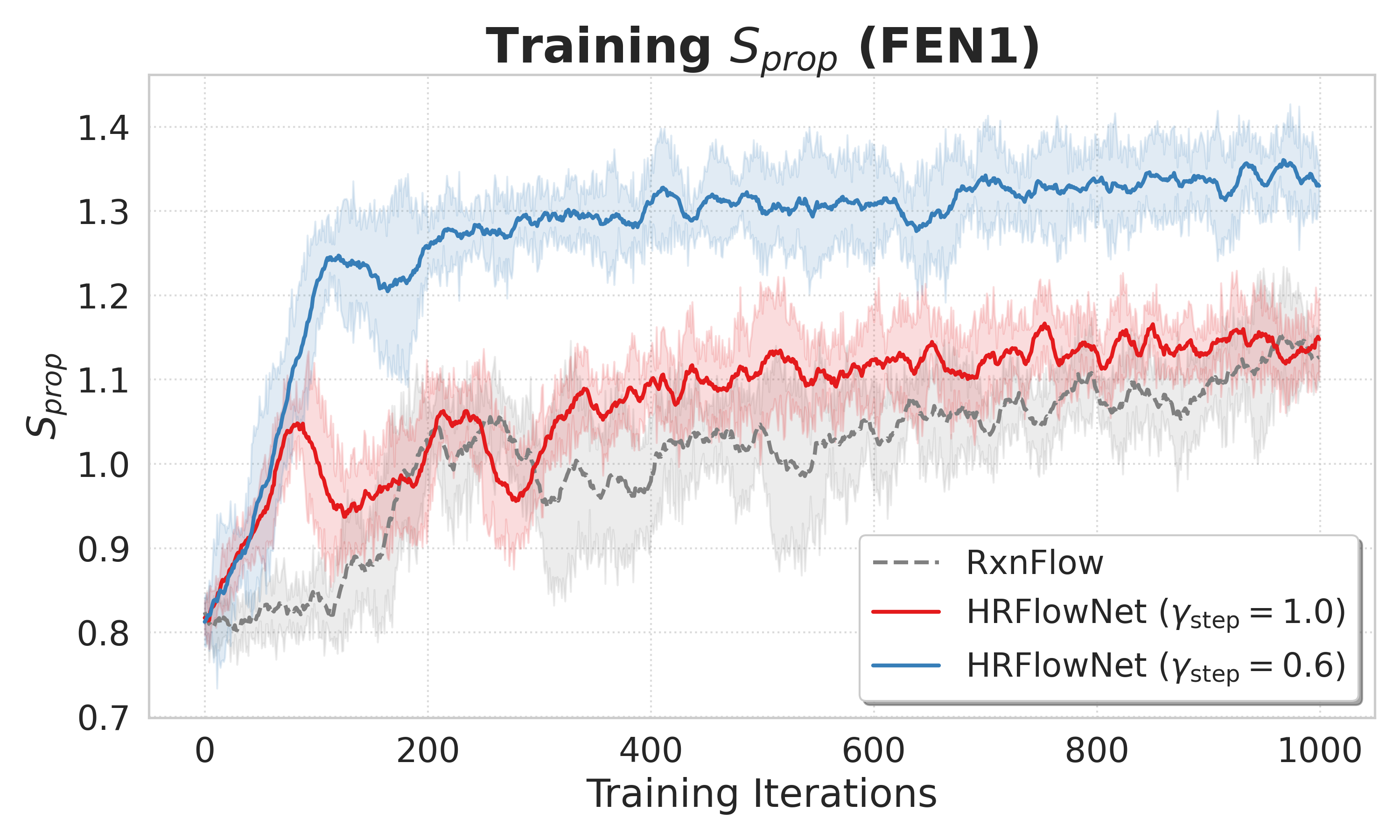}
\caption{Training curves of the common property score $S_{\mathrm{prop}}$
on all five targets.
Each panel shows the RxnFlow baseline and two HRFlowNet settings from the original experiments,
$\gamma_{\mathrm{step}}=1.0$ and $\gamma_{\mathrm{step}}=0.6$. Lines denote the EWMA-smoothed
four-run mean ($\alpha=0.2$), and shading denotes one standard deviation
across runs at each iteration.}
\label{fig:all-curves}
\end{figure*}

\paragraph{Training curves for all targets.}

Figure~\ref{fig:all-curves} extends the training-convergence figure in the
main paper to all five targets. Curves report the common unweighted
$S_{\mathrm{prop}}$ rather than the conditional training reward, allowing
direct comparison across methods and reward conditions. For HRFlowNet, the
figure contrasts the default depth discount
($\gamma_{\mathrm{step}}=0.6$) with no depth discount
($\gamma_{\mathrm{step}}=1.0$). Lines show the exponentially weighted moving
average (EWMA) of the four-run mean with $\alpha=0.2$; shaded regions show one
standard deviation across runs at each iteration.

\section{Reward-Matched Comparisons and Computational Cost}
\label{sec:reward-matched-cost}

In the additional ADRB2 comparison, both methods used the same
building-block set, reaction templates, property rewards, and top-100
selection rules. We evaluated each method with reaction-depth discounts
$\gamma_{\mathrm{step}}$ of 1.0 and 0.6. During migration to the A800 setup
for the rebuttal experiments, we rebuilt the building-block hierarchy. These
HRFlowNet runs used the refactored implementation with 10,025 clusters and a
full-path TB backward factor of 1 (\texttt{PB=none}). The original
full-library HRFlowNet experiments used 10,042 clusters and the
reverse-route-count factor $1/N_{\mathrm{rev}}(m)$. RxnFlow retained its
native backward policy and building-block subsampling. Because the encoders
and backward factors differ, the observed differences apply to these
framework configurations.

Table~\ref{tab:adrb2-reward-matched} reports the selected top-100 results
and training costs. Table~\ref{tab:adrb2-unique} summarizes all unique
successfully docked molecules from the same runs.

Starting from the input SDF, preparing the building-block data and the
10,025-cluster hierarchy for the refactored HRFlowNet took 49 min 23 s. The
sampled peak CPU proportional set size (PSS) of the preprocessing process
group was 8.53 GiB. The prepared data and hierarchy can be reused when the
building blocks, reaction templates, and preprocessing settings are fixed.

\twocolumn[{%
\begin{minipage}{\textwidth}
\centering
\small
\setlength{\tabcolsep}{4pt}
\captionof{table}{ADRB2 reward-matched comparison and training costs.}
\label{tab:adrb2-reward-matched}
\begin{tabular*}{\textwidth}{@{\extracolsep{\fill}}lccccccc@{}}
\toprule
& & \multicolumn{4}{c}{Diversity-constrained top 100}
  & \multicolumn{2}{c}{Training cost} \\
\cmidrule(lr){3-6}\cmidrule(l){7-8}
Method & $\gamma_{\mathrm{step}}$ & \shortstack{Mean Vina\\(kcal/mol)}
& Mean QED & \shortstack{Mean forward\\reactions} & One-step (\%)
& \shortstack{Wall time\\(h)} & \shortstack{Peak GPU\\memory (GiB)} \\
\midrule
RxnFlow & 1.0 & -11.742 & 0.6442 & 1.71 & 52 & 11.11 & 6.64 \\
RxnFlow & 0.6 & -12.110 & 0.6751 & 1.02 & 99 & 10.03 & 7.18 \\
HRFlowNet (refactored, \texttt{PB=none}) & 1.0 & -12.059 & 0.6841 & 2.49 & 10 & 12.62 & 16.87 \\
HRFlowNet (refactored, \texttt{PB=none}) & 0.6 & -12.243 & 0.7027 & 1.01 & 99 & 11.78 & 17.64 \\
\bottomrule
\end{tabular*}
\par\smallskip
\parbox{\textwidth}{\footnotesize Each condition used one seed and 64,000 generation attempts. Molecular
scores and forward reaction counts are reported for the
diversity-constrained top 100 selected from the successful, deduplicated
pool. Training wall time sums the elapsed time of the training segments and
includes docking. GPU memory is the sampled peak attributed to the training
process group, including its scoring subprocesses. Each run used one NVIDIA
A800 80 GB GPU.}
\par\medskip
\captionof{table}{ADRB2 generation statistics before top-100 selection.}
\label{tab:adrb2-unique}
\begin{tabular*}{\textwidth}{@{\extracolsep{\fill}}lcccc@{}}
\toprule
Method & $\gamma_{\mathrm{step}}$ & \shortstack{Unique successfully\\docked molecules}
& \shortstack{Mean forward\\reactions} & \shortstack{Mean Vina\\(kcal/mol)} \\
\midrule
RxnFlow & 1.0 & 59,878 & 1.808 & -8.178 \\
RxnFlow & 0.6 & 60,489 & 1.055 & -8.595 \\
HRFlowNet (refactored, \texttt{PB=none}) & 1.0 & 62,461 & 2.552 & -8.300 \\
HRFlowNet (refactored, \texttt{PB=none}) & 0.6 & 62,698 & 1.119 & -8.533 \\
\bottomrule
\end{tabular*}
\par\smallskip
\parbox{\textwidth}{\footnotesize Both means use all unique molecules successfully docked during each run,
before QED and diversity filtering. The reaction count is the number of
reactions executed during forward generation. The planning lengths in Table~\ref{tab:steps_results} of the main paper are the step counts of successful AiZynthFinder plans.}
\end{minipage}\par\medskip
}]

\section{Software and Computing Environment}

Training and Uni-Dock scoring for the main-paper experiments were performed
on a server running Ubuntu 24.04.4 LTS with two Intel Xeon Platinum 8357B
CPUs at 2.70 GHz (64 physical cores and 128 logical CPUs in total), 251.5
GiB of system memory, and three NVIDIA GeForce RTX 4090 GPUs. Each GPU reported
49,140 MiB (approximately 48 GiB) of device memory, and each training or
Uni-Dock run used a single GPU. The NVIDIA driver version was 570.211.01.
The training environment used Python 3.10.19, PyTorch 2.9.1 with a CUDA
12.8 build, PyTorch Geometric 2.7.0, \texttt{torchgfn} 2.3.1, RDKit
2023.9.6, and Uni-Dock Tools 0.0.1.

Retrosynthetic evaluation was performed on the same operating system with
Python 3.12.13, AiZynthFinder 4.4.1, RDKit 2023.9.6, and ONNX Runtime 1.26.0.

\end{document}